\documentclass[11pt]{article}

\usepackage[final]{acl}

\usepackage{times}
\usepackage{latexsym}
\usepackage{comment}
\usepackage{multirow}

\usepackage{xcolor}
\usepackage{booktabs}
\usepackage{amssymb}
\usepackage{longtable}
\definecolor{pos1}{HTML}{a1d99b}  %
\definecolor{pos2}{HTML}{41ab5d}  %
\definecolor{pos3}{HTML}{006d2c}  %
\definecolor{neg1}{HTML}{fc9272}  %
\definecolor{neg2}{HTML}{ef3b2c}  %
\definecolor{neg3}{HTML}{a50f15}  %

\usepackage[T1]{fontenc}

\usepackage[utf8]{inputenc}
\usepackage{booktabs}
\usepackage{url}
\usepackage{amsmath}
\usepackage{longtable}
\usepackage{booktabs}

\usepackage{tikz}
\usetikzlibrary{
    arrows.meta,
    positioning,
    calc,
    fit,
    shapes.geometric,
    shapes.symbols
}

\definecolor{navy}{RGB}{8,20,45}
\definecolor{goodgreen}{RGB}{22,120,45}
\definecolor{badred}{RGB}{170,0,0}

\tikzset{
    title/.style={
        font=\bfseries\fontsize{22}{24}\selectfont,
        text=navy,
        align=center
    },
    label/.style={
        font=\bfseries\fontsize{14}{16}\selectfont
    },
    arrow/.style={
        -{Latex[length=4mm]},
        line width=1.5pt,
        draw=navy
    },
    panel/.style={
        rounded corners=8pt,
        draw=navy,
        line width=1.2pt
    }
}

\usepackage{microtype}

\usepackage{inconsolata}

\usepackage{graphicx}

\usepackage{tikz}
\usepackage{xcolor}
\usepackage{helvet}
\usepackage{amssymb}

\definecolor{dark}{HTML}{2C3E50}
\definecolor{blue1}{HTML}{3498DB}
\definecolor{blue2}{HTML}{EBF5FB}
\definecolor{green1}{HTML}{27AE60}
\definecolor{green2}{HTML}{EAFAF1}
\definecolor{red1}{HTML}{E74C3C}
\definecolor{red2}{HTML}{FDEDEC}
\definecolor{orange1}{HTML}{E67E22}
\definecolor{orange2}{HTML}{FEF5E7}
\definecolor{purple1}{HTML}{8E44AD}
\definecolor{purple2}{HTML}{F4ECF7}
\definecolor{gray1}{HTML}{95A5A6}
\definecolor{gray2}{HTML}{F2F3F4}
\definecolor{textdark}{HTML}{1A1A2E}

\title{The Style of Thinking:\\ Linguistic Fingerprints of Reasoning Traces}

\author{
  {\bf Alessio Miaschi\textsuperscript{1}, Cristiano Ciaccio\textsuperscript{1,2}, Felice Dell'Orletta\textsuperscript{1}, Giulia Venturi\textsuperscript{1}}\\
    \textsuperscript{1}Istituto di Linguistica Computazionale ``Antonio Zampolli'' (CNR-ILC)\\ 
    ItaliaNLP Lab, Pisa \\
    \textsuperscript{2}Department of Computer Science, University of Pisa, Pisa \\
    \texttt{\{name.surname\}@ilc.cnr.it}
}

\begin{document}
\maketitle
\begin{abstract}
Reasoning models generate extended chains of thought before producing a final answer, yet little is known about how linguistic characteristics model the style of thinking. We introduce a framework to extract the linguistic fingerprints of reasoning traces produced by seven thinking LLMs across three model families and four reasoning benchmarks, using morpho-syntactic, syntactic, and lexical features. We find that models exhibit distinct linguistic styles, whose distinctiveness decreases with model scale and is negatively associated with model accuracy. Comparing successful and unsuccessful traces reveals linguistic features of reasoning style shared across models and benchmarks, including differences in trace length, discourse markers, and expressions of uncertainty. These differences are strongest at the beginning and end of the reasoning process, suggesting that the linguistic framing of a problem and the formulation of its final answer are particularly informative about reasoning success\footnote{Data is available at the following repository: \url{https://github.com/alemiaschi/style-of-thinking}.}.
\end{abstract}

\section{Introduction}
\label{sec:intro}

\begin{figure}[t]
\centering
  \includegraphics[width=1\columnwidth]{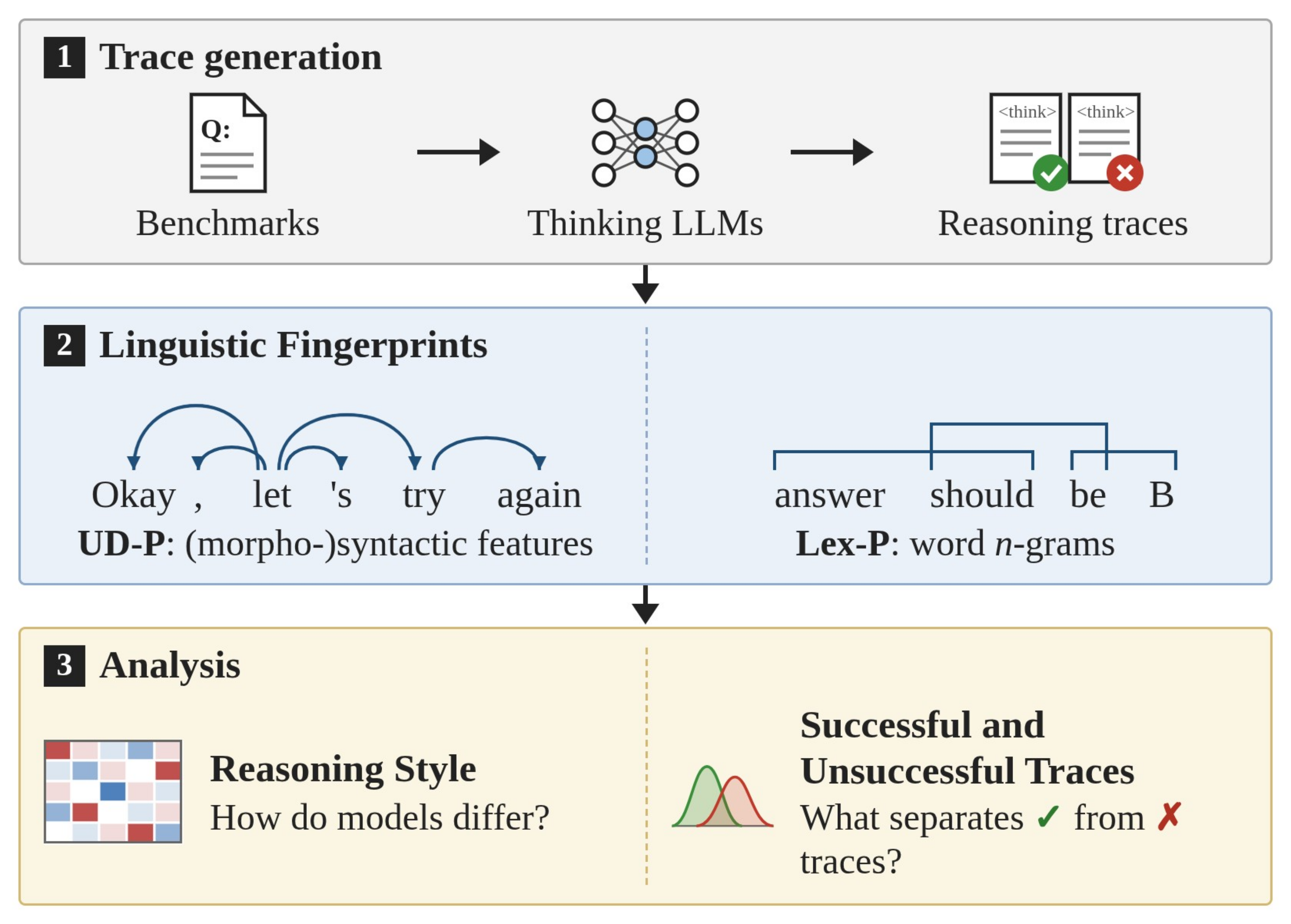}
  \caption{Overview of the framework. Reasoning traces are collected from thinking LLMs and labelled by outcome (1), represented through two linguistic fingerprints, i.e. (morpho-)syntactic features and word $n$-grams (2), and used to compare reasoning styles across models and to separate successful from unsuccessful traces (3).}
  \label{fig:framework}
\end{figure}

Recent advances in large language models (LLMs) have given rise to a new generation of \emph{reasoning} or \emph{thinking} models, systems explicitly post-trained to generate intermediate reasoning steps before producing a final answer \cite{wei2022chain,kojima2022large}. Techniques such as Chain-of-Thought prompting \cite{wei2022chain}, self-consistency decoding \cite{wang2023selfconsistency}, and reinforcement learning from verifiable rewards \cite{guo2025deepseek} have enabled models to tackle complex multi-step problems \cite{rein2024gpqa,sprague2024musr,suzgun-etal-2023-challenging} with remarkable effectiveness. %
At the same time, reasoning traces have increasingly become an object of study themselves, %
fostering a growing body of research that investigates multiple aspects of reasoning traces. These works range from model-internal representations \cite{afzal-etal-2025-knowing} to observable characteristics such as lexical markers that encode uncertainty, hedging expressions, logical organization \cite{jiang-etal-2025-makes,vanhoyweghen2026lexical,li-etal-2026-schoenfelds}, apparent metacognition processes \cite{wang-etal-2025-wait,daliberti-ribeiro-2026-illusion,liu2025understanding,kargupta2026cognitive} such as self-reflection and verification \cite[DeepSeek-R1's \textit{Aha moment}]{guo2025deepseek}. %
However, existing work on reasoning traces has primarily focused on a narrow, pre-selected set of signals, e.g., specific lexical cues. %
As a consequence, little is known about whether reasoning traces exhibit stable \textit{linguistic fingerprints} that characterize the style of thinking of different models. Interestingly, the role of linguistic features in characterizing argumentative discourse is well attested in research on human argumentation and discourse, where the use of linguistic markers to signal logical relationships has been shown to correlate with reasoning and writing quality \cite{intaraprawat1995use,lee2016interactions}. This suggests that linguistic features can be used to characterize how reasoning is expressed in language, a perspective that has not yet been systematically applied to the analysis of LLM reasoning traces.

To address this gap, we introduce a novel framework for analyzing reasoning traces that treats them as linguistic productions. The framework reconstructs the linguistic fingerprints of each reasoning trace through two complementary perspectives. The first draws on the \textit{linguistic profiling} approach introduced by \citet{vanHalteren:2004} and represents each trace through the distribution of morpho-syntactic and syntactic features extracted from text. %
The second relies on traditional \textit{n-gram analysis} and represents each trace through the distribution of recurrent word n-grams capturing its lexical realization. We use these linguistic fingerprints to: i) characterize the reasoning style of multiple models independently of the reasoning outcome; %
ii) compare successful and unsuccessful reasoning traces to identify the linguistic features that characterize them (see Figure \ref{fig:framework} for an overview of the proposed approach). %
Both analyses are conducted across models of different sizes and architectural families and over multiple reasoning benchmarks, allowing us to distinguish properties that are shared across models, model-specific, or affected by intra-family parameter scaling.

\textbf{Contributions:} \textit{i)} we introduce a fully data-driven framework for reconstructing the linguistic fingerprints of reasoning traces; \textit{ii)} we provide a large-scale characterization of the style of thinking of seven state-of-the-art reasoning models, showing that they exhibit distinct linguistic fingerprints whose distinctiveness decreases with increasing model scale and is associated with lower accuracy; \textit{iii)} we identify the linguistic fingerprints associated with successful and unsuccessful reasoning traces, showing that these differences emerge primarily at the boundaries of the reasoning process.

\section{Related Works}
\label{sec:rel_work}

Intermediate reasoning steps have been exploited for process supervision
\cite{lightman2024lets}, self-consistency \cite{wang2023selfconsistency},
uncertainty estimation \cite{farquhar2024detecting}, and chain-of-thought
monitoring \cite{baker2025monitoring,zhao2025chain}. This has motivated a
growing interest in which properties of reasoning traces are most informative
about their effectiveness. While a line of research focuses on inspecting the internal model representations during reasoning \cite{afzal-etal-2025-knowing,sun2026llm,scalena2026beyond}, a second one focuses on observable characteristics of the traces themselves: lexical cues such as uncertainty markers, hedging expressions and psycholinguistic categories \cite{vanhoyweghen2026lexical,ahtisham2026llm}, manifestation of cognitive elements involved in the reasoning process \cite{kargupta2026cognitive} structural organization, such as branching, verification and backtracking patterns \cite{jiang-etal-2025-makes,li-etal-2026-schoenfelds}, and the interaction between trace form and problem complexity \cite{NEURIPS2025_9b26ad15} that have been shown to relate to reasoning outcomes. %
Contrary to previous studies, our framework applies a fully data-driven approach in which linguistic markers are extracted directly from reasoning traces to reconstruct their linguistic fingerprints. This approach is motivated by previous studies relying on linguistic profiling, which have shown that linguistic properties automatically extracted from texts can be successfully used to model different aspects of linguistic productions, ranging from authorship \citep{vanHalteren:2004} and readability level \cite{feng-etal-2010-comparison} to the native language of their authors \cite{10.1162/coli_a_00323}.

\section{Approach}
\label{sec:approach}

The linguistic fingerprint %
framework we introduce consists of three main steps. First, we collect reasoning traces from seven open-weight thinking LLMs (\S\ref{sec:models}) prompted on four benchmarks covering diverse reasoning skills (\S\ref{sec:data}), pairing each trace with the final model prediction and labeling it as successful or unsuccessful according to the gold reasoning outcomes. Second, we extract two sets of linguistic fingerprints: \textit{i)} an inventory of 124 %
morpho-syntactic and syntactic features extracted from the traces automatically parsed according to the Universal Dependencies (UD) annotation framework \cite{de-marneffe-etal-2021-universal} (referred to as UD-feature profile, \textit{UD-P}), and \textit{ii)} %
the full list of word $n$-grams occurring in the traces (referred to as lexical feature profile \textit{Lex-P}).
Third, we use %
the sets of extracted features for two analyses. The first is aimed at characterizing the reasoning style of each model independently of the reasoning outcome, identifying the features that distinguish models and benchmarks and examining whether these stylistic differences are associated with model performance across reasoning benchmarks. The second compares successful and unsuccessful reasoning traces, both at the level of the complete trace and throughout the reasoning process. For the latter analysis, each trace is segmented into ten ordered segments (deciles), allowing us to track how the features evolve from the beginning to the end of the reasoning process.

\subsection{Models}
\label{sec:models}

We select seven open-weight reasoning models spanning three distinct architectural families. From the Qwen3 family \cite{yang2025qwen3}, we use five models at increasing parameter scales -- \texttt{Qwen3-1.7B}, \texttt{Qwen3-4B}, \texttt{Qwen3-8B}, \texttt{Qwen3-14B}, and \texttt{Qwen3-32B} -- to study how model size affects both task performance and the informativeness of linguistic features as proxies for reasoning style. To broaden the analysis beyond a single model family, %
we additionally evaluate two models, drawn from different architectural families: \texttt{OLMo-3-7B-Think} \cite{team2025olmo}, and \texttt{GLM-Z1-9B} \cite{glm2024chatglm}. All seven models natively support a thinking mode that produces explicit reasoning traces. %

\subsection{Data}
\label{sec:data}

To elicit reasoning traces, we prompt the models on a set of established reasoning benchmarks covering diverse types of reasoning. All benchmarks are formulated as closed-ended tasks (multiple-choice or yes/no) with gold answers, allowing reasoning traces to be automatically labeled as successful or unsuccessful according to the model prediction.  %
They include: \textbf{GPQA} \cite{rein2024gpqa}, a set of 448 graduate-level multiple-choice questions in biology, physics, and chemistry, designed to be challenging even for domain experts; the \textit{murder mysteries} subset of \textbf{MuSR} \cite{sprague2024musr} (125 instances), a collection of multi-step soft reasoning tasks presented as free-text narratives, which requires the model to identify a culprit based on evidence of means, motive, and opportunity; \textbf{StrategyQA} \cite{geva2021did}, a benchmark of 2,290 yes/no questions that require implicit multi-step reasoning strategies, where the reasoning steps needed to answer the question are not explicitly stated in the prompt; we use the training set (1,603 instances) for which gold labels are publicly available; %
\textbf{BIG-Bench Hard} (BBH) \cite{suzgun-etal-2023-challenging}, from which we select four subtasks covering causal, temporal, pragmatic, and logical reasoning: \textit{causal judgement} (187 instances), \textit{date understanding} (250), \textit{snarks} (178), and \textit{logical deduction (three objects)} (250).

\subsection{Experimental Setting}
\label{sec:setting}

\paragraph{Trace Generation and Evaluation.} For each model-benchmark pair, we generate reasoning traces by prompting the model with the task input and enabling the thinking mode, which produces an explicit reasoning trace enclosed within \texttt{<think>} and \texttt{</think>} tokens before the final prediction. We use the recommended generation parameters for each model and design task-specific prompts that instruct the model to reason about the problem and then provide its answer (full details in Appendix~\ref{app:generation_details}). Based on the model's final prediction, we compute accuracy on each benchmark and partition the reasoning traces into two groups, referred to as \textit{successful} and \textit{unsuccessful} traces, depending on whether they are associated with correct or incorrect predictions, respectively.

\paragraph{Linguistic Fingerprints.} They include two sets: \textit{i)} an inventory of 124 morpho-syntactic and syntactic features obtained by annotating the traces with the Stanza pipeline \cite{qi-etal-2020-stanza} and processing them with Profiling-UD \cite{brunato-etal-2020-profiling}, a tool that automatically extracts a wide set of features from texts annotated according to the UD formalism. They range from raw text properties to more complex features, such as Parts-of-Speech, dependency relations, global and local parsed tree structures, the use of subordination\footnote{For a detailed description of the linguistic features used in our setting see Appendix \ref{app:LingFeat}.}, and \textit{ii)} the full distribution of recurrent word $n$-grams occurring in each reasoning trace, capturing reasoning style through surface lexical patterns rather than abstract linguistic structure.

\paragraph{Analysis of reasoning style.}
\label{par:model_comparison} 
It has been modeled in terms of \textit{linguistic distinctiveness}, which captures how much a model's linguistic fingerprint deviates from the cross-model average.
Since models are evaluated across multiple reasoning benchmarks, we first normalize feature values within each benchmark to control for benchmark-specific variation. For every feature, we standardize raw values independently for each benchmark by converting them into $z$-scores, and then average these normalized values across the traces generated by each model. Specifically, for each feature and benchmark, the resulting value represents the average normalized deviation of a model from the benchmark-level mean, where positive and negative values indicate higher and lower feature values than the average trace in that benchmark, respectively. We refer to this normalized deviation from the cross-model average as the \textit{linguistic distinctiveness} of a model for a given feature. We summarize a model's overall linguistic distinctiveness across features by averaging the absolute values of these deviations, obtaining $\overline{|z|}$. This captures how far, on average, a model's linguistic profile departs from the average profile, independently of the direction of the deviation. To rank features according to their linguistic distinctiveness, we estimate how much of the variation underlying each distinctiveness value is attributable to the model rather than to the benchmark. For each feature, we perform a two-way fixed-effects ANOVA with \textit{model} and \textit{benchmark} as factors and compute the corresponding $\eta^2$ effect sizes (see Appendix~\ref{app:profiling_details} for details)\footnote{For robustness, we also fitted a mixed-effects model with prompt-level random intercepts and model and family fixed effects, obtaining highly consistent feature rankings (Spearman's $\rho > 0.999$).}. $\eta^2_{\text{model}}$ measures the proportion of the total variance explained by differences between models, whereas $\eta^2_{\text{benchmark}}$ measures the proportion explained by differences between benchmarks. For example, $\eta^2_{\text{model}}=0.4$ indicates that 40\% of the variance of that feature is explained by which model generated the reasoning trace. %
For the lexical profile, we retain only $n$-grams occurring in at least three of the four benchmarks, thereby filtering out benchmark-specific vocabulary while preserving lexical patterns shared across tasks.

\paragraph{Analysis of Successful and Unsuccessful Traces.} %
For each %
UD-P and Lex-P feature we \textit{i)} compare its distribution across traces leading to correct and incorrect predictions -- in terms of feature values for the former, and of relative frequencies for the latter -- through a Mann--Whitney $U$ test, and \textit{ii)} quantify the magnitude of the difference with Cohen's $d$ effect size. Multiple comparisons are controlled within each view separately, through the Benjamini-Hochberg procedure for false discovery rate (FDR) correction. %
At the trace level, each feature %
is aggregated over the whole trace. To study how the two groups diverge along the reasoning process, we additionally segment each trace into ten equal-width bins corresponding to deciles of its sentence sequence ($D_1$ the first 10\% of sentences, up to $D_{10}$ the final 10\%), and average each feature and $n$-gram frequency within each decile, yielding a sequence $(\mathbf{f}_{D_1}, \ldots, \mathbf{f}_{D_{10}})$ per trace. %

\section{Results}
\label{sec:results}

\begin{table}[t!]
\centering
\small
\setlength{\tabcolsep}{4pt}
\begin{tabular}{lrrrr}
\toprule
\textbf{Model} & \textbf{GPQA} & \textbf{MuSR} & \textbf{Strat.QA} & \textbf{BBH} \\
\midrule
Baseline & 27.7 & 50.0 & 54.0 & 37.2 \\
\midrule
Qwen3-1.7B & 31.9 & 55.6 & 61.5 & 76.1 \\
Qwen3-4B & 43.1 & 61.6 & 70.9 & 85.8 \\
Qwen3-8B & 55.8 & 60.0 & 74.8 & 86.5 \\
Qwen3-14B & 56.0 & 70.0 & 77.1 & 87.1 \\
Qwen3-32B & 63.2 & 68.0 & 80.7 & 88.4 \\
OLMo-3-7B & 33.3 & 61.2 & 70.7 & 82.3 \\
GLM-Z1-9B & 55.1 & 61.6 & 73.2 & 85.5 \\
\bottomrule
\end{tabular}
\caption{Accuracy of each model on the four datasets along with the random baseline.}
\label{tab:performance}
\end{table}

\begin{figure*}[t]
\centering
  \includegraphics[width=0.97\textwidth]{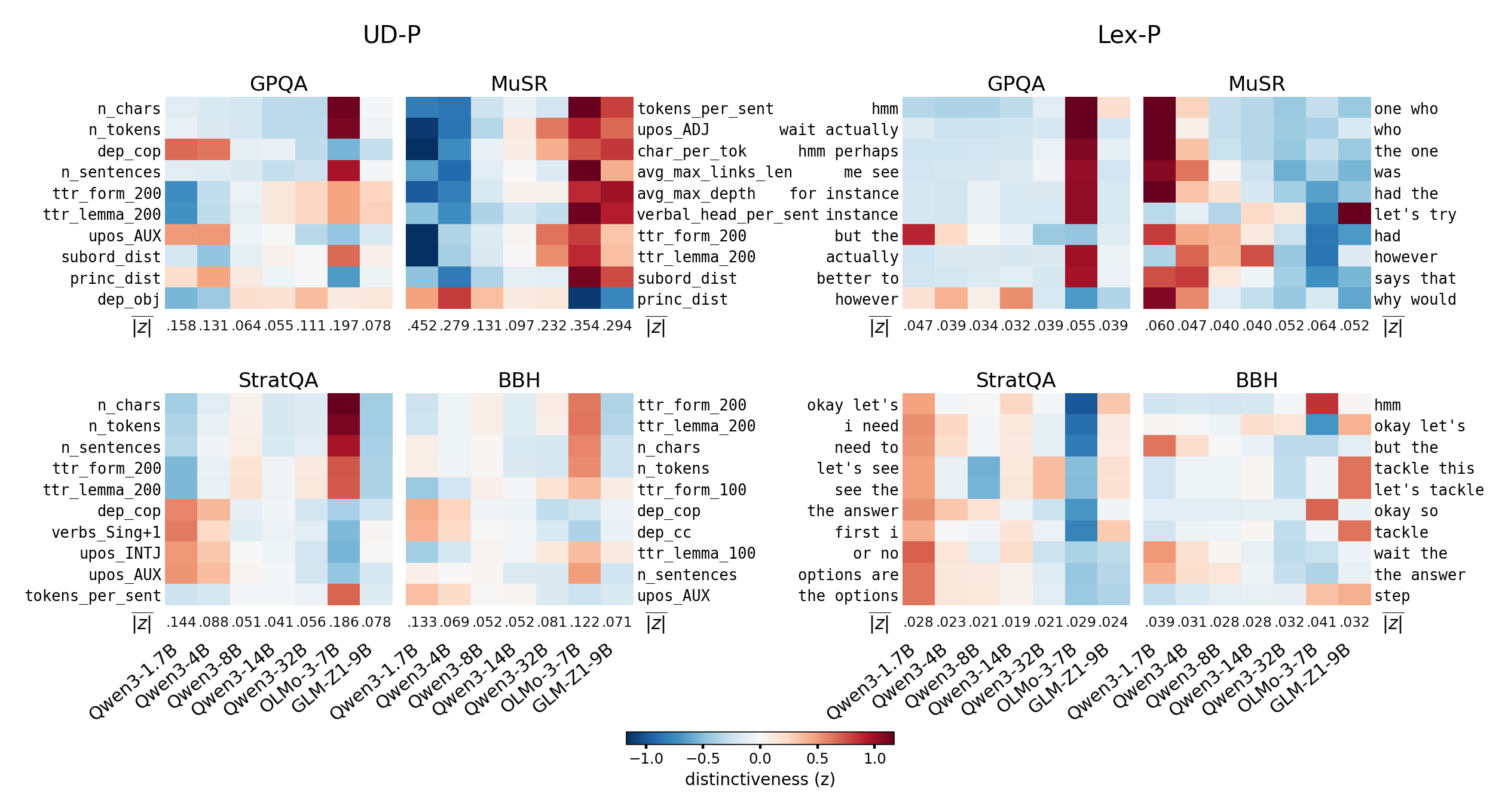}
    \caption{Per-benchmark UD-P and Lex-P distinctiveness profiles of reasoning traces. Rows correspond to the 10 features with the highest linguistic distinctiveness. Each cell reports a model's feature-level linguistic distinctiveness. %
    The bottom row reports the overall linguistic distinctiveness of each model, computed as $\overline{|z|}$ across features.}
  \label{fig:varying_features}
\end{figure*}

Before analyzing the linguistic profiles of reasoning traces, we briefly examine overall model performance. Table~\ref{tab:performance} reports the accuracy of each model on the four benchmarks, along with a random baseline. %
Overall, performance improves with model size within the Qwen3 family, while the two cross-family models achieve slightly lower accuracy despite comparable parameter counts. Across benchmarks, BBH is the most accessible (all models above 76\%), while GPQA and MuSR prove substantially more challenging (63.2\% and 70\% at best, respectively). These differences in model performance provide useful context for interpreting the subsequent analyses.

\subsection{The Linguistic Fingerprint of Reasoning Traces}
\label{sec:fingerprint}

Figure~\ref{fig:varying_features} reports, for each benchmark, the 10 features with the highest linguistic distinctiveness, for both UD-P and Lex-P. Each cell represents the feature-level linguistic distinctiveness of a model, expressed as its normalized deviation from the cross-model average within that benchmark. The bottom row reports the overall linguistic distinctiveness of each model, computed as the mean absolute deviation across features ($\overline{|z|}$)\footnote{Appendix~\ref{app:feature_values} reports the raw mean values of the features for each model and benchmark.}.%
Row-wise, we can observe that the amount of variation is largely task-dependent: MuSR elicits by far the most differentiated profiles ($\overline{|z|}$ up to about $0.45$), plausibly because its free-text narrative format leaves models more freedom in organizing their reasoning, whereas the reasoning style induced by BBH and StrategyQA appears to be less distinctive. Interestingly, this holds for both UD-P and Lex-P, thus suggesting that they represent a distinguishing fingerprint of the traces. The correspondence is also visible at the feature level: \texttt{OLMo-3-7B} combines \textit{i)} the highest values for features encoding the length of the traces (\emph{n\_chars}, \emph{n\_tokens}), the length of the sentences composing the trace (\textit{tokens\_per\_sent}) and their syntactic complexity in terms of subordinate clauses (\textit{subord\_dist}) and length of syntactic relations (\textit{avg\_max\_links\_len}), as well as lemmas and forms variety (\emph{ttr\_form|lemma\_200}), but e.g., the lowest distribution of verbs at the first singular person (\textit{verb\_sing+1}), with \textit{ii)} a lexicon dominated by hesitation markers (\emph{hmm}, \emph{wait actually}), but by a lower presence of personal lexical patterns (\textit{I need}, \textit{first I}). 

Column-wise, instead, the heatmaps reveal a stable ordering of the models by distinctiveness that is consistent across benchmarks and across the two profiles: \texttt{OLMo-3-7B} is systematically the most distinctive model, whereas the three Qwen3 models and \texttt{GLM-Z1-9B} depart far less from the cross-model average. Within the Qwen3 family, this ordering is monotonic in scale -- distinctiveness decreases from 1.7B to 32B on every benchmark -- indicating that \textbf{larger models exhibit aspects of reasoning style that are progressively closer to the cross-model average}. 

We can also observe that the linguistic distinctiveness of each model is negatively correlated with its accuracy across benchmarks (28 model-benchmark points), both in terms of (morpho-)syntactic features (Spearman $\rho = -0.527$, $p = 0.004$) and lexical patterns ($\rho = -0.594$, $p = 0.001$). This suggests that models with a reasoning style closer to the cross-model average tend to achieve higher accuracy. Interestingly, this association is not necessarily expected, as there is no a priori reason for the cross-model average to be closer to the best-performing models. However, the three most accurate models (Qwen3-32B, Qwen3-14B and Qwen3-8B) are also the three least distinctive, while the two models with the most distinctive linguistic fingerprints, Qwen3-1.7B and OLMo-3-7B, are the two least accurate.

\subsection{Fingerprints of Successful and Unsuccessful Reasoning}
\label{sec:fingerprint_correct_incorrect}

\begin{figure}[t!]
\centering
  \includegraphics[width=1\columnwidth]{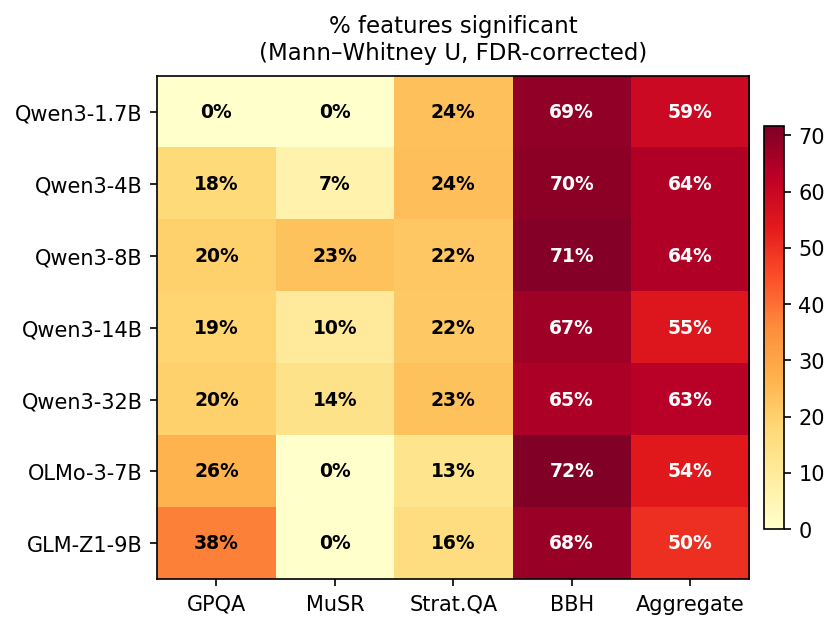}
  \caption{\% of significant Profiling-UD features for all the tested models and datasets.}
  \label{fig:significant_heatmap_pud}
\end{figure}

\begin{figure}[t!]
\centering
  \includegraphics[width=1\columnwidth]{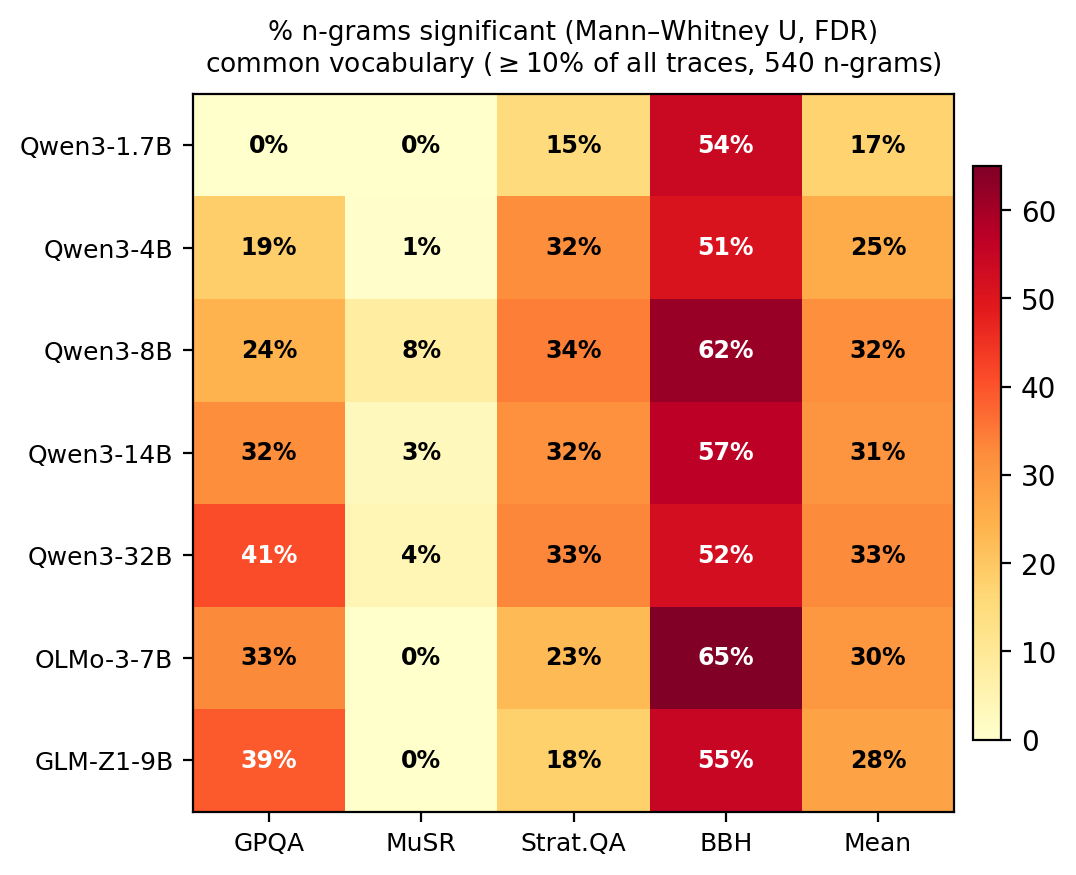}
  \caption{\% of significant $n$-grams for all the tested models and datasets.}
  \label{fig:significant_heatmap_ngrams}
\end{figure}

\subsubsection{Trace-Level Analysis}
\label{sec:results_trace}

\begin{figure}[t]
\centering
  \includegraphics[width=1\columnwidth]{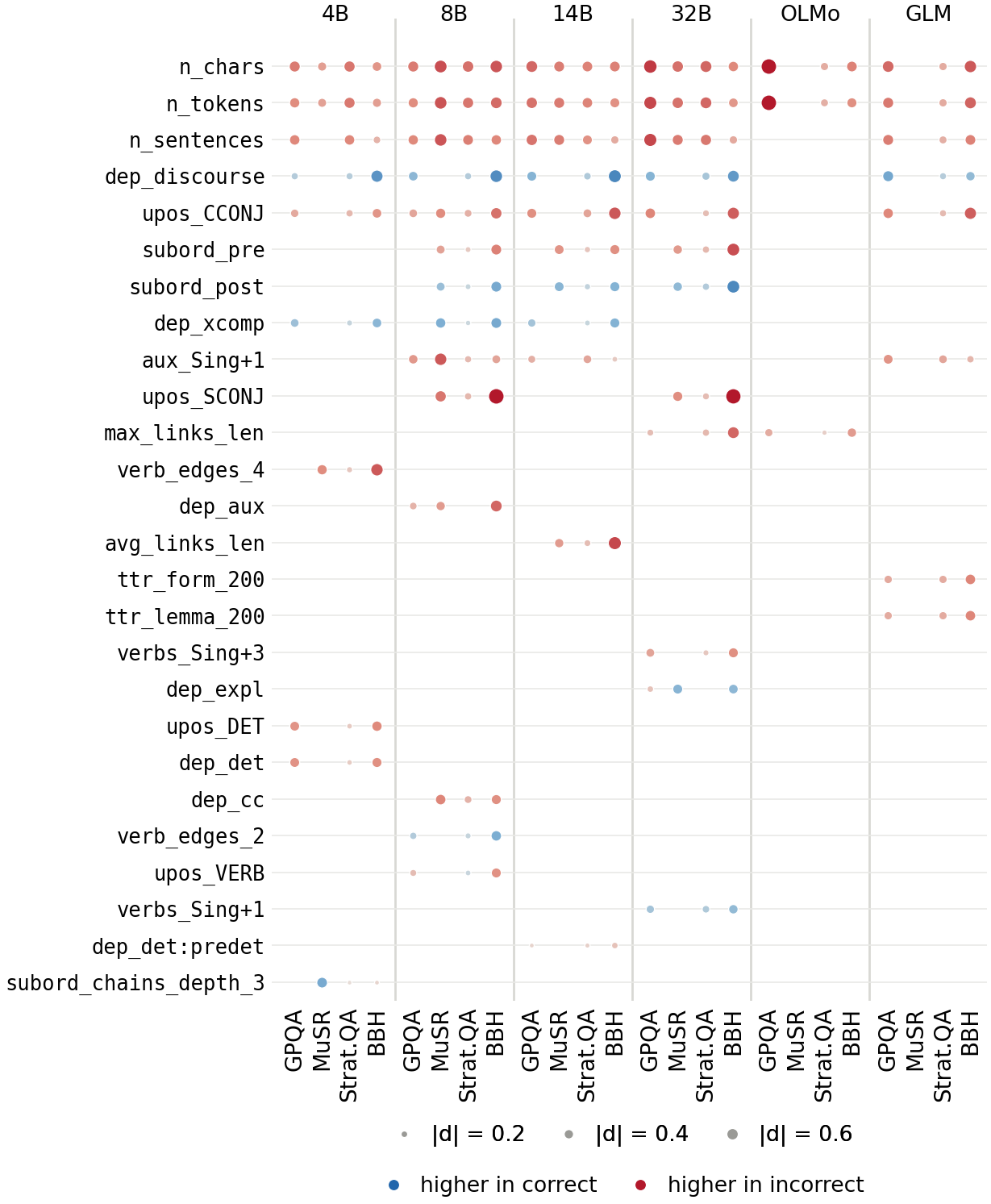}
  \caption{Profiling-UD features separating successful from unsuccessful reasoning
traces. Dot area represents $|$Cohen's $d|$, colour its sign (blue: higher in successful traces); empty: not significant. All features significant in $\geq$3 benchmarks for at least one model.}
  \label{fig:effect-size-ud}
\end{figure}

\begin{figure}[t]
\centering
  \includegraphics[width=1\columnwidth]{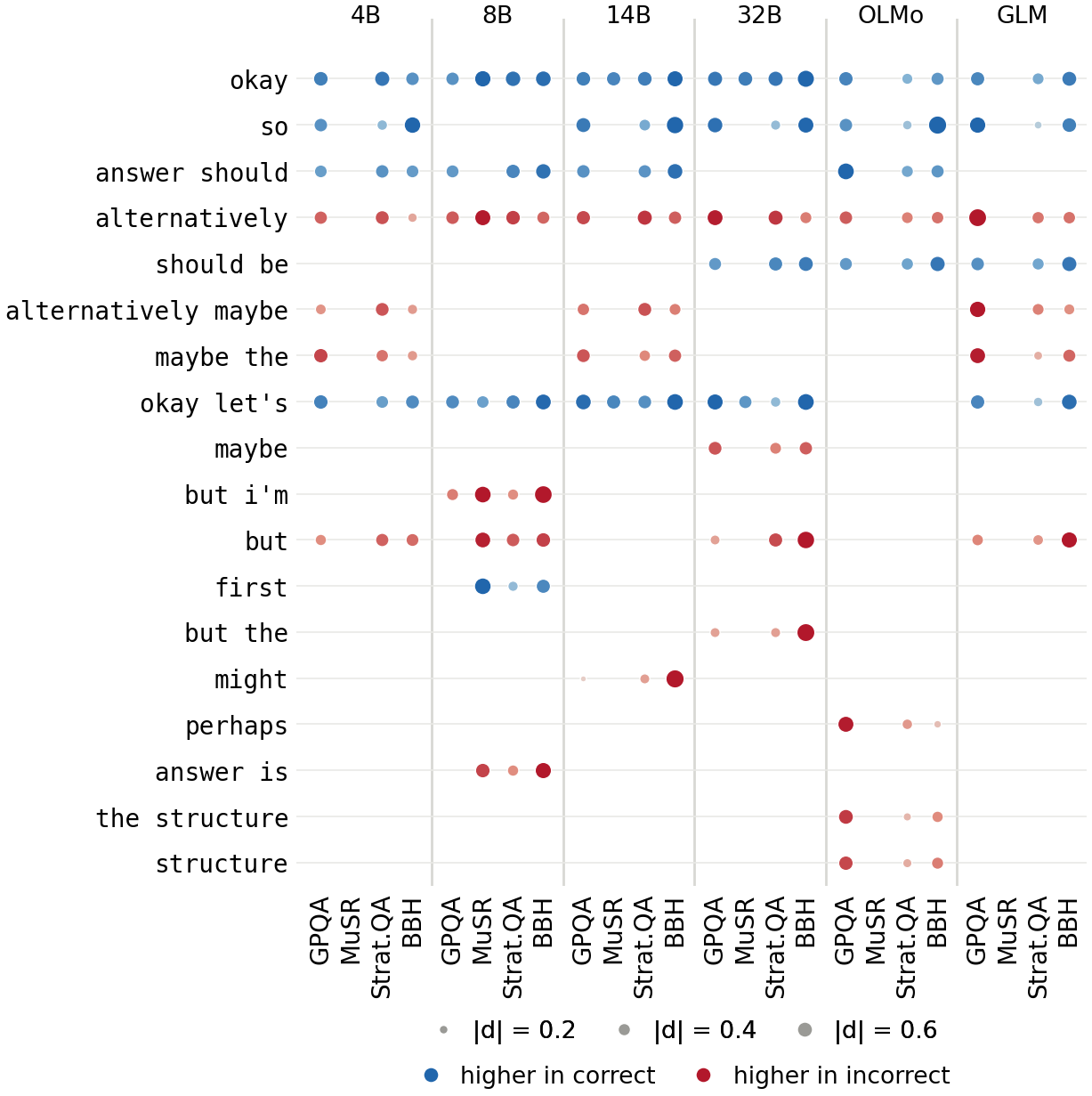}
  \caption{N-grams separating successful from unsuccessful reasoning traces. Dot area represents $|$Cohen's $d|$, colour its sign (blue: higher in successful traces); empty: not significant. Per model, the four strongest n-grams per direction among those significant in $\geq$3 benchmarks.}
  \label{fig:effect-size-ngram}
\end{figure}

After analyzing the linguistic fingerprints of the reasoning traces, we now turn to how the same properties distribute across successful and unsuccessful reasoning traces. Since $n$-grams lack the common denominator provided by the fixed Profiling-UD feature inventory, we compute their proportions on a shared vocabulary obtained by retaining every $n$-gram occurring in at least 10\% of all reasoning traces (554 in total). This vocabulary is defined once over the entire corpus and used for every model and benchmark, allowing the percentages of statistically significant $n$-grams to be directly compared across datasets and models. When considering reasoning traces across all benchmarks, we observe that the percentage of linguistic features significantly distinguishing successful from unsuccessful traces is generally higher for (morpho-)syntactic features than for lexical patterns. Interestingly, the two profiles show different trends across model sizes, as shown in Figures \ref{fig:significant_heatmap_pud} and \ref{fig:significant_heatmap_ngrams}. For Lex-P, the percentage of significant $n$-grams tends to increase with model size within the Qwen3 family, reaching 33\% for Qwen3-32B. This trend is less evident for (morpho-)syntactic features, where Qwen3-4B and 8B show the highest percentages (64\%), closely followed by Qwen3-32B (63\%).

Figures~\ref{fig:effect-size-ud} and~\ref{fig:effect-size-ngram} provide a more detailed characterization of these aggregate results by reporting the Cohen's $d$ effect sizes of Profiling-UD features and $n$-grams, %
in at least three benchmarks for each model\footnote{Appendix \ref{app:details_correct_incorrect} reports the raw mean values of the features for each model and benchmark according to successful and unsuccessful reasoning traces.}.
Notably, Qwen3-1.7B is the only model for which neither Profiling-UD features nor $n$-grams %
vary significantly across benchmarks, and is thus not included in the figures. One possible explanation is its very low performance in particular on two of the benchmarks (see Table \ref{tab:performance}).
By contrast, the larger models of the Qwen3 family display the largest sets of Profiling-UD features significantly distinguishing successful from unsuccessful reasoning traces, suggesting more pronounced differences in their linguistic style. This trend is less evident for $n$-grams, whose shared lexical patterns remain much sparser across models, reflecting the greater variability of lexical realizations. Despite this difference, we can observe that several features of both types are shared %
across multiple models and benchmarks, indicating the existence of a common reasoning style associated with reasoning quality.
In particular, three length-related features (\textit{n\_chars}, \textit{n\_tokens}, and \textit{n\_sentences}) consistently show higher values in unsuccessful traces across models and datasets, as indicated by the negative effect sizes, whose magnitude is represented by the size of the dots in the figures. This pattern suggests that \textbf{generating more text does not necessarily correspond to more effective reasoning}. 
A second group of shared features concerns discourse organization and clause linking. Among these, the discourse relation \textit{dep\_discourse} (linking e.g., `Okay' to `let' in `Okay, let's try to', or `wait' to `states' in `Wait, the problem states that') is more frequent in successful traces, while coordinating conjunctions (\textit{upos\_CCONJ}) are more frequent in unsuccessful traces. 
Interestingly, the lexical analysis reveals a similar trend: $n$-grams, such as \textit{answer should}, \textit{should}, \textit{should be}, are positively associated with successful reasoning across all models, whereas expressions, such as \textit{but I'm}, \textit{alternatively}, \textit{alternatively maybe}, are more characteristic of unsuccessful traces as markers introducing alternative or competing lines of reasoning. These findings suggest that %
\textbf{successful traces tend to contain discourse markers possibly signaling commitment to a solution, whereas unsuccessful traces more often introduce alternatives or revisions of the current reasoning}.

Model-specific patterns emerge mainly from UD-P. %
For example, the larger models of the Qwen3 family show opposite effects for subordinate clauses preceding (\textit{subord\_pre}) and following (\textit{subord\_post}) the main clause,  suggesting that reasoning success may be associated not with subordination per se, but with structurally simpler subordinate configurations \cite{Miller:1998}. This pattern is particularly evident for Qwen3-32B, which shows the largest effect sizes.
Finally, MuSR exhibits relatively few shared Profiling-UD features across benchmarks, a trend that is even more pronounced for $n$-grams, where only the larger models of the Qwen3 family show lexical patterns recurring across multiple benchmarks.

\subsubsection{Decile-Level Analysis}
\label{sec:results_sentence}

\begin{table}[t!]
\centering
\small
\begin{tabular}{lcc}
\toprule
Decile & ProfilingUD & \textit{n}-grams \\
       & \% sig.\ feats & \% sig.\ \textit{n}-grams \\
\midrule
$D_1$ & \textbf{28.89} & \textbf{12.69} \\
$D_2$ & 18.73 & 11.24 \\
$D_3$ & 14.79 & 10.20 \\
$D_4$ & 14.72 & 9.49 \\
$D_5$ & 14.52 & 10.66 \\
$D_6$ & 14.86 & 10.84 \\
$D_7$ & 16.02 & 11.40 \\
$D_8$ & 17.64 & 11.40 \\
$D_9$ & 17.92 & 12.16 \\
$D_{10}$ & \textbf{39.71} & \textbf{14.95} \\
\midrule
\textit{$D_1$ \& $D_{10}$ (mean)} & \textit{34.30} & \textit{13.82} \\
\textit{$D_2$--$D_9$ (mean)}    & \textit{18.77} & \textit{11.39} \\
\bottomrule
\end{tabular}
\caption{Mean percentage of significant features (ProfilingUD) and \textit{n}-grams per positional decile of the reasoning trace, averaged over the seven models and four datasets ($7\times4=28$ curves).}
\label{tab:decile-mean-significance}
\end{table}

\begin{figure}[t]
\centering
  \includegraphics[width=1\columnwidth]{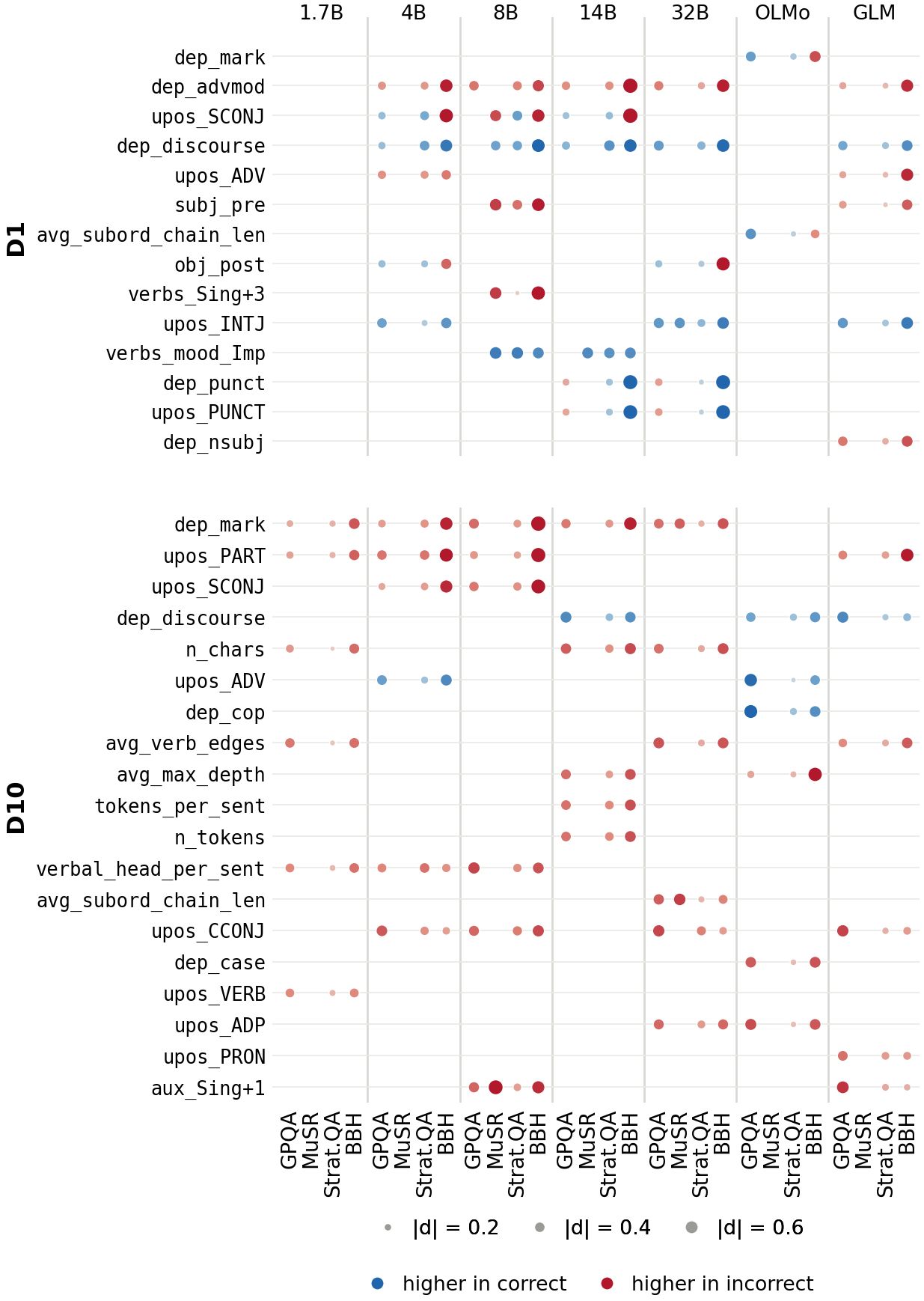}
  \caption{Profiling-UD features separating successful from unsuccessful traces at
the first (D1) and last (D10) decile. Dot area is $|$Cohen's $d|$, colour its sign
(blue: higher in successful traces); empty: not significant. Per model and decile,
the six features with largest mean $|d|$ among those significant in $\geq$3
benchmarks.}
  \label{fig:decili-top20}
\end{figure}

\begin{figure}[t]
\centering
  \includegraphics[width=1\columnwidth]{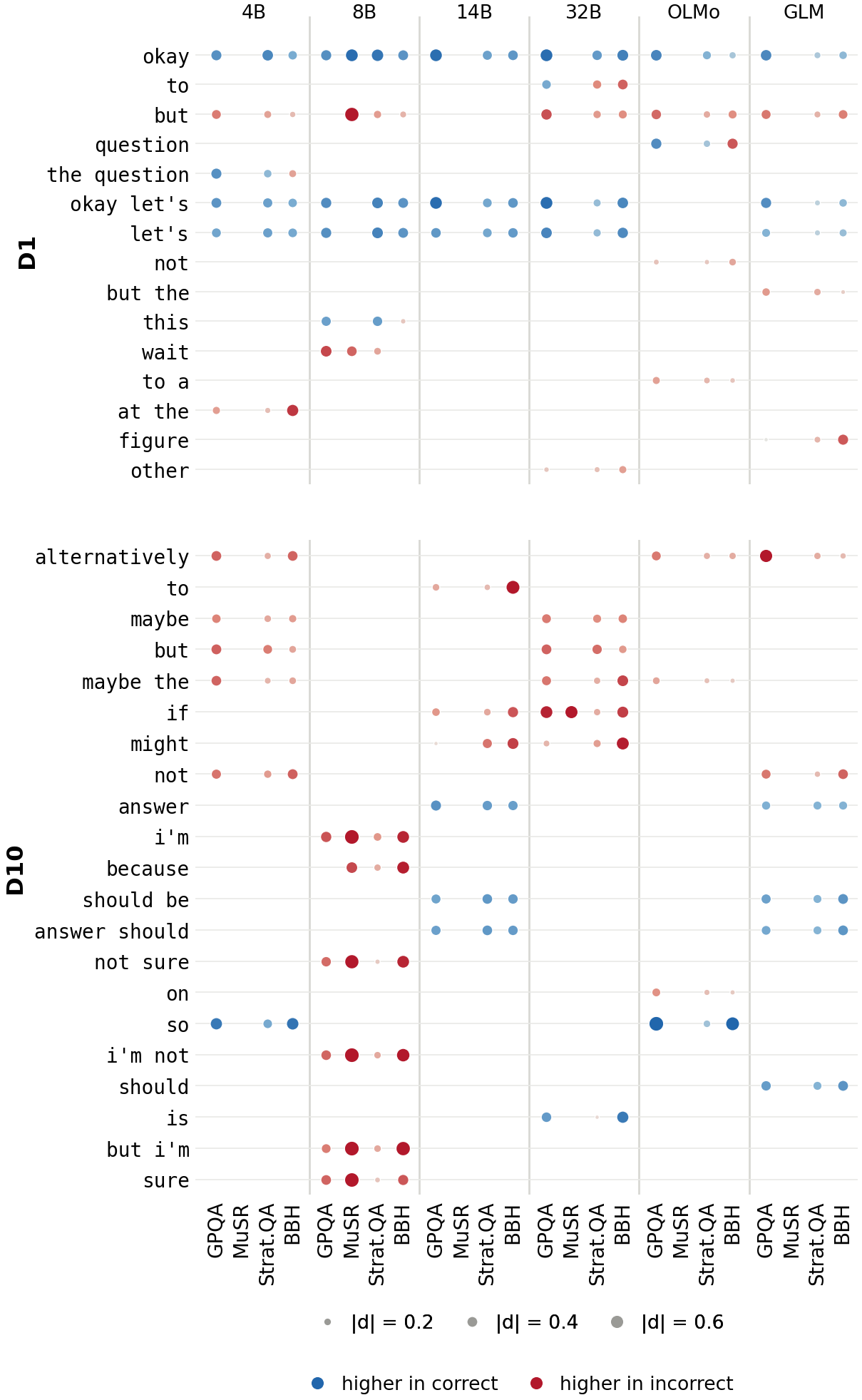}
  \caption{N-grams separating successful from unsuccessful traces at the first (D1)
and last (D10) decile. Dot area is $|$Cohen's $d|$, colour its sign (blue: higher
in successful traces); empty: not significant. Per model and decile, the six
n-grams with largest mean $|d|$ among those significant in $\geq$3 benchmarks.}
  \label{fig:ngram-decili}
\end{figure}

Table~\ref{tab:decile-mean-significance} reports, for each decile, the mean
percentage of significant ProfilingUD features and $n$-grams, computed over the
ProfilingUD features and over the shared $n$-gram vocabulary introduced
in Section~\ref{sec:results_trace}. Percentages are averaged over the seven models and the four benchmarks\footnote{Per-decile percentages for each model and benchmark, and divided between successful and unsuccessful traces, are reported in Appendix~\ref{app:deciles}.}. Overall, we can observe a marked U-shaped pattern: high values in the initial decile, lower percentages across the central portion, and a pronounced increase in the final decile. This suggests that \textbf{the linguistic differences between successful and unsuccessful traces concentrate in the initial problem-framing stage and in the final stages leading to answer formulation}. The concentration of signal in the early trace is consistent with prior work showing that task-relevant information in chain-of-thought is localized in its initial tokens \cite{mehrafarin2026chain}, while the late-trace increase plausibly reflects the stage at which the answer is formulated. Therefore, we focus the following feature-level analysis on them. %

Figures~\ref{fig:decili-top20} and~\ref{fig:ngram-decili} report, respectively, the Profiling-UD features and the $n$-grams that vary significantly and in a consistent direction between successful and unsuccessful traces in at least three benchmarks, ranked by absolute Cohen's $d$.
At the initial stage of the reasoning process ($D_1$), the most discriminative Profiling-UD features shared across models capture how reasoning is linguistically framed. Successful traces are characterized by discourse relations (\textit{dep\_discourse}), verbs in the imperative mood (\textit{verbs\_mood\_Imp}), e.g., `let', `wait' and interjections (\textit{upos\_INTJ}, e.g., `Okay', `Well'), whereas unsuccessful traces are more often associated with adverbial modifiers (\textit{dep\_advmod}, e.g., `First' in `First, I need to understand the scenario'). The lexical analysis mirrors this pattern: $n$-grams such as \textit{okay} and \textit{let's} are positively associated with successful reasoning, whereas expressions such as \textit{wait} and \textit{but} characterize unsuccessful traces. Interestingly, the case of imperative verbs highlights the complementary nature of our approach to characterizing the linguistic fingerprints of reasoning traces. While Profiling-UD captures abstract linguistic patterns, such as verbal mood, independently of their lexical realization, the $n$-gram analysis identifies specific expressions, such as `wait', which is more frequently associated with unsuccessful traces. This makes the Profiling-UD analysis potentially applicable across languages, as it relies on linguistic categories shared across languages. Overall, these findings suggest that \textbf{successful reasoning traces establish the reasoning process more directly, whereas unsuccessful ones are more likely to exhibit hesitation and the exploration of alternative reasoning paths expressed through first-person subject constructions}.

At the final stage of the reasoning process ($D_{10}$), both Profiling-UD features and $n$-grams are predominantly characterized by negative effect sizes, indicating stronger associations with unsuccessful traces. For Profiling-UD, the most recurrent features involve clause markers (\textit{dep\_mark}, e.g., because'), coordinating and subordinating conjunctions (\textit{upos\_CCONJ} and \textit{upos\_SCONJ}), particles (\textit{upos\_PART}, e.g., not', to'), and more articulated verbal structures (\textit{avg\_verb\_edges})\footnote{Profiling-UD feature capturing the average number of dependents attached to verbal predicates.}, suggesting that unsuccessful reasoning traces end with more complex clause-linking and verbal constructions. The lexical analysis reinforces this picture, with expressions such as \textit{not sure}, \textit{I'm not}, and \textit{but I'm} consistently associated with unsuccessful reasoning. This correspondence is particularly evident for Qwen3-8B, where first-person auxiliary constructions (\textit{aux\_Sing+1})\footnote{Mainly instantiated by expressions such as I'm torn', I'm confused', I'm not sure', and `I'm stuck'.} align closely with lexical markers of uncertainty such as \textit{I'm not} and \textit{but I'm}. Overall, these findings suggest that \textbf{explicit expressions of uncertainty during answer formulation are a robust indicator of unsuccessful reasoning}, in line with \newcite{vanhoyweghen2026lexical}. Unlike the Profiling-UD analysis, however, the final decile also contains positively associated $n$-grams, including \textit{answer should} and \textit{should be}.

\section{Conclusion}
\label{sec:conclusion}

We introduced a fully data-driven framework for characterizing the linguistic fingerprints of reasoning traces by representing each trace through a linguistic profile combining morpho-syntactic, syntactic, and lexical features. We first showed that models exhibit distinct reasoning styles across benchmarks. Within the Qwen3 family, these styles become progressively less distinctive as model scale increases, and linguistic distinctiveness is negatively associated with accuracy across model--benchmark pairs. We then compared successful and unsuccessful traces, identifying linguistic patterns associated with reasoning outcomes. Successful traces tend to be shorter and to exhibit more direct discourse organization, while unsuccessful traces more often contain alternative reasoning paths and expressions of uncertainty. These differences are particularly pronounced at the beginning and end of the reasoning process, highlighting the initial framing of the problem and the final formulation of the answer as especially informative stages of reasoning.

Overall, our findings highlight the value of combining abstract (morpho-) syntactic features with lexical patterns to characterize how LLMs' reasoning is expressed in language. By relying on the Universal Dependencies framework, our approach captures linguistic phenomena that are modeled by the same features across multiple languages, while also accounting for their language-specific lexical realizations. Unlike approaches based on model-specific internal representations or pre-selected uncertainty estimates, it also provides a flexible and interpretable way to study reasoning traces across different models and tasks.

\section*{Limitations}
\label{sec:limitations}

This study focuses exclusively on English reasoning traces. Since our approach is grounded in the Universal Dependencies framework and Profiling-UD supports multiple languages, extending this analysis to reasoning traces in other languages is a natural next step that the framework readily accommodates.

Our evaluation covers seven models up to 32B parameters. While this range spans three architectural families and multiple scales, larger models with stronger reasoning capabilities may exhibit different linguistic patterns. Extending to larger models remains a priority, subject to computational constraints.

All benchmarks used in this study involve multiple-choice or binary tasks, where correctness is binary and automatically verifiable. Whether similar linguistic markers emerge in open-ended generative tasks, where output quality is continuous rather than categorical, remains an open question.

Finally, our findings establish correlations between linguistic features and model outcomes, but do not demonstrate a causal relationship. Future work could explore whether actively modifying the linguistic profile of reasoning traces -- such as through activation steering or constrained decoding -- leads to measurable changes in reasoning outcomes.

\subsection*{Acknowledgments}

This work has been supported by the LLMs4EU ``Large Language Models for the European Union'' project, funded by the European Union through the Digital Europe Programme (DIGITAL-2024-AI-B-06-LANGUAGE - GA 101198470) under the grant agreement 101198470. Partial support was also received by the project “Ordering Data for Efficient Representation Learning” (IsCd8\_ORDER), funded by CINECA under the ISCRA initiative, for the availability of HPC resources and support.

\bibliography{custom}

\newpage
\clearpage

\appendix

\section{Generation Details and Prompts}
\label{app:generation_details}

\paragraph{Inference setup.} All reasoning traces are generated with vLLM in \texttt{bfloat16}, with a maximum context length of $32{,}000$ tokens and up to
$12{,}288$ newly generated tokens (reasoning plus answer). We enable each model's
thinking mode (\texttt{enable\_thinking=True}), so that the model produces an
explicit reasoning trace delimited by \texttt{<think>} and \texttt{</think>} before
the final prediction; the length of the reasoning is left unconstrained. We use each model's recommended sampling parameters: for the Qwen3 family, temperature $0.6$, top-$p$ $0.95$, top-$k$ $20$, and min-$p$ $0$; for OLMo-3-7B-Think and GLM-Z1-9B we use the default parameters recommended on their respective model cards.

\paragraph{Prompt format.} Each problem is presented with a task-specific system
prompt and a user message containing the question and the answer options. The model
is instructed to reason inside its \texttt{<think>} block and then output a single
line \texttt{Answer: X}. The user message follows the template

\begin{quote}\small\ttfamily
[narrative, if any]\\
Question: <question>\\
A) <option A>\\
B) <option B>\\
\ldots\\
After your thinking, reply with ONLY: Answer: X\\
(where X is one of A, B, \ldots).
\end{quote}

\noindent and the task-specific system prompts are the following.

\vspace{2pt}
\noindent\textbf{GPQA.}
\begin{quote}\small\ttfamily
You are a precise scientific reasoning assistant. You will think through problems
carefully inside your <think> block. After thinking, you must output ONLY a single
line in this exact format: Answer: X where X is one of A, B, C, or D. Do not write
anything else after your thinking.
\end{quote}

\noindent\textbf{MuSR.}
\begin{quote}\small\ttfamily
You are a careful reasoning assistant. Read the narrative closely and think through
the problem step by step inside your <think> block. After thinking, you must output
ONLY a single line in this exact format: Answer: X where X is the letter of the
correct choice (A, B, C, ...). Do not write anything else after your thinking.
\end{quote}

\noindent\textbf{StrategyQA.}
\begin{quote}\small\ttfamily
You are a careful reasoning assistant. Think through the question step by step inside
your <think> block, breaking it down into sub-questions if needed. After thinking, you
must output ONLY a single line in this exact format: Answer: X where X is A (for Yes)
or B (for No). Do not write anything else after your thinking.
\end{quote}

\noindent\textbf{BBH.}
\begin{quote}\small\ttfamily
You are a careful reasoning assistant. Think through the question step by step inside
your <think> block. After thinking, you must output ONLY a single line in this exact
format: Answer: X where X is the letter of the correct choice (A, B, C, ...). Do not
write anything else after your thinking.
\end{quote}

\paragraph{Answer extraction and evaluation.} We split each generation at the
\texttt{</think>} token into the reasoning trace and the final answer, and extract the predicted option letter from the \texttt{Answer:~X} line, with regular-expression fallbacks (\texttt{\textbackslash boxed\{X\}}, ``the answer is X'', ``(X)'', ``\textbf{X}'', or the last standalone A--F token). A prediction is scored correct if the extracted letter matches the gold option letter. Accuracy is the fraction of correct predictions for each model--benchmark pair, and the reasoning traces are partitioned into \emph{correct} and \emph{incorrect} groups accordingly.

\section{Linguistic features used for profiling the reasoning traces}
\label{app:LingFeat}

\begin{table*}[ht!]
\small
    \centering
\setlength{\tabcolsep}{3pt}
\begin{tabular}{p{10cm}|p{5cm}}
\toprule
{\bf Linguistic phenomenon} & \textbf{Label} \\ \midrule
{\bf Raw Text Properties}\\
Average sentence length in tokens & \textit{tokens\_per\_sent}\\ 
Average word length in characters & \textit{char\_per\_tok}\\ 
Text length in characters, tokens and sentences & \textit{n\_chars}; \textit{n\_tokens}; \textit{n\_sentences} \\
\midrule
{\bf Lexical Variety}\\
Type/Token ratio for the fist 100 and 200 words and lemmas & \textit{ttr\_form|lemma\_100|200}\\ \midrule
{\bf Morphosyntactic information}\\
Distribution of UD Parts of Speech & \textit{upos\_*}\\ 
   Lexical density, calculated as the ratio of content tokens (verbs, nouns, adjectives and adverbs) over the total number of tokens in a text & \textit{lexical\_density}\\ \midrule
 {\bf Dependency Syntactic Relations}\\
  Distribution  of  UD dependency  relations & \textit{dep\_*}\\ \midrule
{\bf Global and Local Parsed Tree Structures}\\
  Average depth of the whole syntactic trees (calculated as the longest path, in terms of occurring dependency relations, from the root of the dependency tree to some leaf) & \textit{avg\_max\_depth}\\
  Average and maximum dependency relation lengths (calculated as the number of tokens occurring linearly between the syntactic head and its dependent) & \textit{avg\_links\_len} and \textit{max\_links\_len}; \textit{avg\_max\_links\_len}\\
  Average depth of embedded prepositional complement chains governed by a nominal head and distribution of chains by depth & \textit{avg\_prep\_chain\_len} and \textit{prep\_chain\_depth\_*} \\ 
   Average clause length (calculated in terms of the average number of tokens per clause, where the number of clauses corresponds to the ratio between the number of tokens in a sentence and the number of either verbal or copular heads) & \textit{avg\_clause\_len}\\ \midrule
{\bf Order of elements}\\
 Percentage of subjects and objects occurring before or after the verb & \textit{subj\_pre|post} and \textit{obj\_pre|post} \\ \midrule
{\bf Inflectional morphology}\\
 Percentage of lexical verbs and auxiliaries for each inflectional category (tense, mood, verb form, person, number) & \textit{aux\_Sing|Plur+1|2|3}; \textit{aux\_mood\_*}; \textit{aux\_tense\_*}; \textit{aux\_form\_*}; \textit{verbs\_Sing|Plur+1|2|3}; \textit{verbs\_mood\_*}; \textit{verbs\_tense\_*}; \textit{verbs\_form\_*}\\ \midrule
{\bf Verbal Predicate Structure}\\
Distribution of verbal roots & \textit{verbal\_root\_perc}\\ 
 Distribution of verbal heads per sentence & \textit{verbal\_head\_per\_sent}\\
 Average verb arity (calculated as average number of instantiated dependency links sharing the same verbal head) and distribution of verbs by arity & \textit{avg\_verb\_edges} and \textit{verb\_edges\_*}\\ \midrule
{\bf Use of Subordination}\\
  Distribution of principal and subordinate clauses & \textit{subord|prin\_dist}\\
 Average length of subordination chains and distribution of chains by depth & \textit{avg\_subord\_chain\_len} and \textit{subord\_chains\_depth\_*}\\
  Relative order of subordinate clauses with respect to the principal proposition & \textit{subord\_pre|post}\\
  \bottomrule
 \end{tabular}
 \caption{Linguistic features used for linguistic profiling.}
  \label{tab:LingFeat}
\end{table*}

The linguistic profile of each reasoning trace is reconstructed using Profiling-UD \cite{brunato-etal-2020-profiling}, a web-based framework that automatically extracts linguistic features from corpora syntactically annotated according to the Universal Dependencies (UD) formalism \citep{de-marneffe-etal-2021-universal}. They can be grouped into nine categories, each corresponding to a well-defined linguistic phenomenon capturing a different aspect of the style of a linguistic production. These range from raw text properties, such as sentence length, to more complex features, such as the distribution of Parts-of-Speech and dependency relations as defined by the UD schema, and verbal inflectional properties (e.g.\ mood, tense). Additional features capture global and local syntactic structure, such as the structure of verbal predicates, the order of nuclear sentence elements (subject and object) relative to the verb, and the use of subordination. The set also includes the Type/Token ratio to model the lexical variety of traces, computed using the first 100 and 200 word forms or lemmas, thus minimizing the sensitivity of the measure to sample size. By representing reasoning traces through abstract linguistic categories defined within the Universal Dependencies framework, which provides a language-independent inventory of morpho-syntactic and syntactic categories, our approach is inherently multilingual and potentially transferable across languages. In addition, this set of features has been shown to play a highly predictive role when leveraged by traditional learning models on various classification problems \citep{dellorletta-etal-2011-read,Miaschi_Brunato_DellOrletta_2021} and can be also effectively used to profile the knowledge encoded in the internal representations of a pre-trained NLM \cite{miaschi-etal-2020-linguistic} and to test their text generation abilities \cite{miaschi-etal-2024-evaluating}.

Table \ref{tab:LingFeat} presents the full list of linguistic features extracted with Profiling-UD and used to characterize the linguistic profile of the collected reasoning traces. For the list of UD POS refer to \url{https://universaldependencies.org/u/pos/index.html}, of syntactic relations to \url{https://universaldependencies.org/u/dep/index.html}, and of verbal morphological tags \url{https://universaldependencies.org/u/feat/index.html}.

\begin{figure*}[t]
  \centering
  \includegraphics[width=0.85\textwidth]{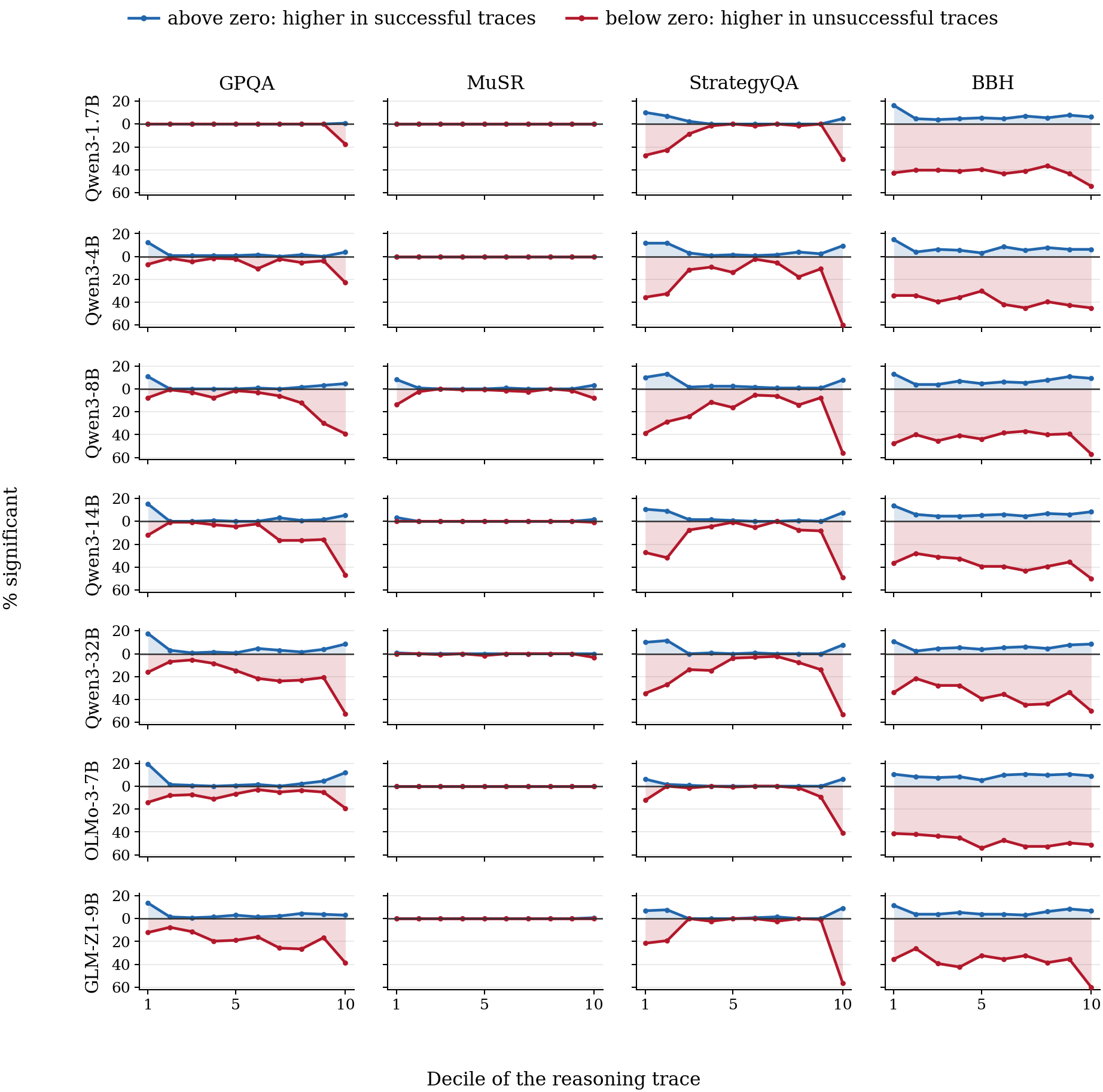}
  \caption{Percentage of ProfilingUD features that significantly separate
  successful from unsuccessful traces at each decile, for all 28
  model--benchmark pairs. Above zero: features higher in successful traces;
  below zero: higher in unsuccessful ones. Axes are labelled in absolute
  values and shared across panels.}
  \label{fig:decile-grid-udp}
\end{figure*}

\begin{figure*}[t]
  \centering
  \includegraphics[width=0.85\textwidth]{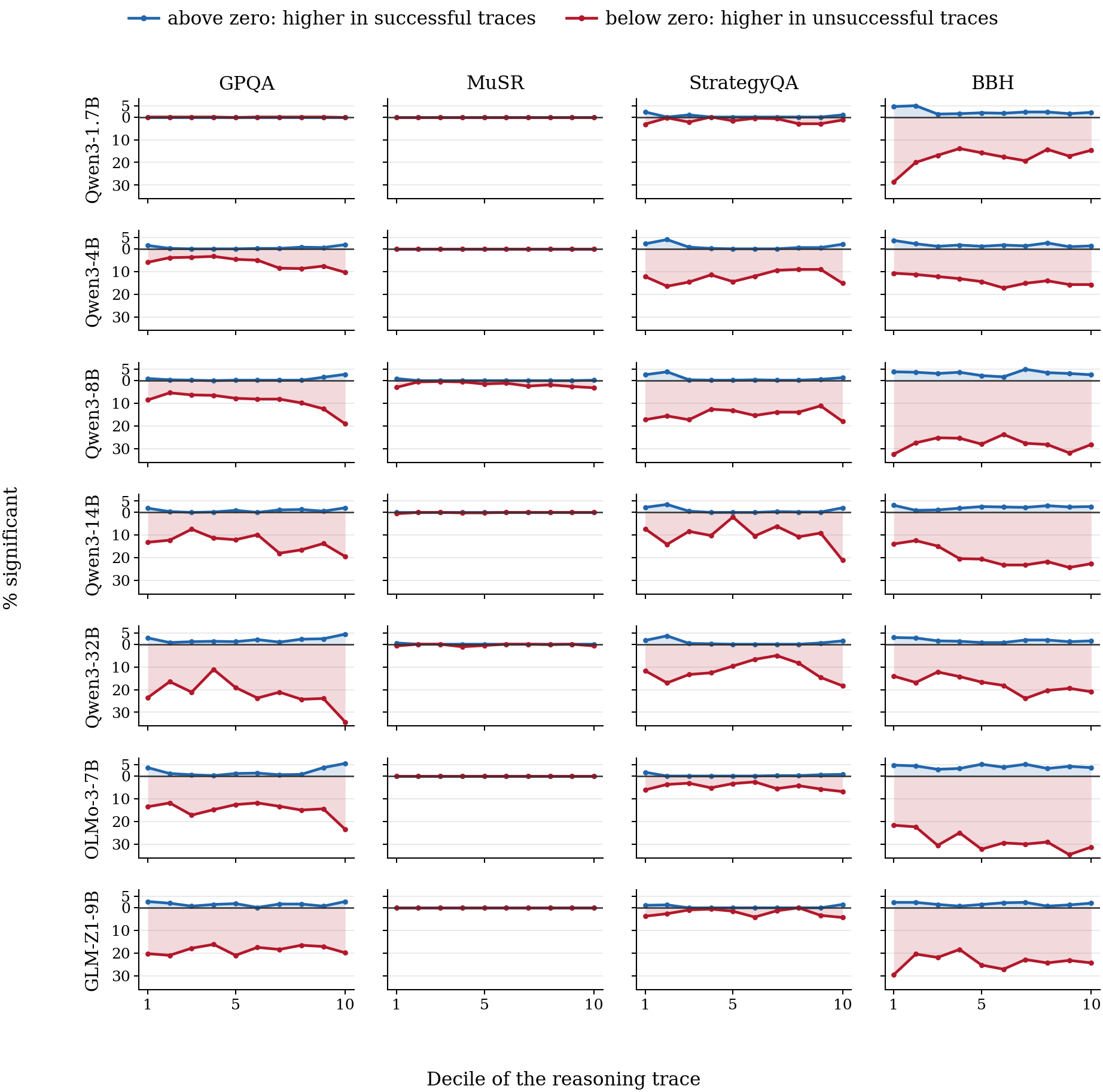}
  \caption{Percentage of $n$-grams that significantly separate
  successful from unsuccessful traces at each decile, for all 28
  model--benchmark pairs. Above zero: features higher in successful traces;
  below zero: higher in unsuccessful ones. Axes are labelled in absolute
  values and shared across panels.}
  \label{fig:decile-grid-lex}
\end{figure*}

\section{Variance Decomposition}
\label{app:profiling_details}

For each feature, we fit a two-way ANOVA with model and benchmark as factors. Denoting by $SS_{\text{model}}$, $SS_{\text{dataset}}$ and $SS_{\text{total}}$ the sums of squares associated with the model factor, the benchmark factor and the
total variation, we define
\[
\eta^2_{\text{model}} = \frac{SS_{\text{model}}}{SS_{\text{total}}},
\qquad
\eta^2_{\text{dataset}} = \frac{SS_{\text{dataset}}}{SS_{\text{total}}},
\]
where $SS_{\text{factor}} = \sum_g n_g (\bar{x}_g - \bar{x})^2$, with $\bar{x}_g$ the mean of group $g$ (a model, or a benchmark), $\bar{x}$ the grand mean, and $n_g$ the number of traces in the group. Each $\eta^2$ thus expresses the fraction of the total variance of the feature explained by the corresponding factor.

\section{Further Details on the Linguistic Profiling of Reasoning Traces}
\label{app:feature_values}
To complement the model fingerprints discussed in the main text, we report here the
raw mean value of every Profiling-UD feature, for each model and each dataset. This
provides the actual magnitudes (e.g.\ the average type--token ratio, sentence length,
or dependency-distance values) underlying the normalized patterns, and makes the
cross-model and cross-dataset differences we comment on directly inspectable. In all
tables, features are ordered by their model $\eta^2$ (computed within the dataset):
features at the top are the most model-discriminative, those at the bottom the least.

Tables~\ref{tab:desc-gpqa}--\ref{tab:desc-bbh} report these values one dataset at a
time. Because each table holds the benchmark fixed, values are directly comparable
across models within a table. Beyond the raw means, we mark statistically significant model-to-model
differences directly in the cells: a symbol in the cell of model $X$ denotes a
significant difference (Mann--Whitney $U$ test, Benjamini--Hochberg FDR-corrected
across all pairwise comparisons within the dataset) from the model that symbol
identifies. The colour of each symbol encodes the direction and magnitude of the
difference: \textcolor{pos3}{green} when $X$ lies above the marked model on that feature and \textcolor{neg3}{red} when it
lies below, with the shade reflecting the effect-size tier (Cohen's $|d|$: light for
$0.2$--$0.5$, medium for $0.5$--$0.8$, strong for $\geq 0.8$); pairs with $|d|<0.2$ are
left unmarked. Consistent with the main analysis, the features that separate models the
most are lexical-variety indices (\texttt{ttr\_form}/\texttt{ttr\_lemma}) and a small
set of morpho-syntactic and syntactic markers (e.g.\ \texttt{upos\_AUX},
\texttt{dep\_cop}).

\section{Further Details on Successful and Unsuccessful Traces}
\label{app:details_correct_incorrect}

To complement the differential analysis in the main text, we report here, for each
dataset, the mean value of every Profiling-UD feature distinguishing between successful and unsuccessful traces. Tables~\ref{tab:corr-gpqa}--\ref{tab:corr-bbh} report these values one dataset at a
time. Each table is restricted to the features that significantly separate correct from
incorrect traces for at least one model, ordered by the largest correct or incorrect
effect size across models. A marker on a cell
indicates that the difference between the two groups is statistically significant for
that model (Mann--Whitney $U$ test, Benjamini--Hochberg FDR-corrected across all
comparisons within the dataset); the marker is \textcolor{pos3}{green} when the feature
is higher in correct traces and \textcolor{neg3}{red} when it is higher in incorrect
ones, with the shade encoding the effect-size tier (Cohen's $|d|$: light for
$0.2$--$0.5$, medium for $0.5$--$0.8$, strong for $\geq 0.8$). Differences with
$|d| < 0.2$ are left unmarked.

\section{Further Details on Decile-Level Results}
\label{app:deciles}

Figures~\ref{fig:decile-grid-udp} and~\ref{fig:decile-grid-lex} present the
decile-level comparison between successful and unsuccessful reasoning traces
for every model--benchmark pair separately, one figure per feature family, and
separate the two directions in which a feature can differ. The amount of signal is governed by the benchmark far more than by the model. Averaged over models and deciles, the share of significant features is 47.2\% on BBH, 17.2\% on StrategyQA and 13.9\% on GPQA for ProfilingUD features, and 23.8\%, 8.9\% and 13.0\% respectively for $n$-grams; within a benchmark, the seven models trace visibly similar curves. MuSR is the exception: it is essentially flat everywhere, with only one model (Qwen3-8B) exceeding 5\% at any decile for ProfilingUD features and none doing so for $n$-grams, which is consistent with its near-chance accuracies. The split by direction shows that the two sides are not symmetric. Across all panels, the share of features higher in unsuccessful traces averages 16.5\%
against 3.2\% for the opposite direction (10.4\% against 1.1\% for $n$-grams),
and peaks at 60.0\% against 19.3\% (34.6\% against 5.6\%). What distinguishes a
failing trace is therefore mostly what it contains in excess, not what it
lacks.

\onecolumn
\begingroup
\scriptsize
\setlength{\tabcolsep}{2pt}
\begin{longtable}{lcccccccc}
\caption{Raw mean feature values on gpqa main, features ordered by $\eta^2$ (model factor). A symbol in model $X$'s cell marks a significant difference (Mann--Whitney $U$, BH-FDR) from the model that symbol denotes; \textcolor{pos3}{green} means $X$ is above that model on the feature, \textcolor{neg3}{red} below, and the shade gives the $|d|$ tier (light $0.2$--$0.5$, medium $0.5$--$0.8$, strong $\geq0.8$).}\label{tab:desc-gpqa}\\
\toprule
\textbf{Feature} & $\eta^2$ & \shortstack{Qwen3\\1.7B\,$\bullet$} & \shortstack{Qwen3\\4B\,$\blacktriangle$} & \shortstack{Qwen3\\8B\,$\blacksquare$} & \shortstack{Qwen3\\14B\,$\blacktriangledown$} & \shortstack{Qwen3\\32B\,$\spadesuit$} & \shortstack{OLMo-3\\7B\,$\blacklozenge$} & \shortstack{GLM-Z1\\9B\,$\bigstar$} \\
\midrule
\endfirsthead
\multicolumn{9}{c}{\tablename\ \thetable\ -- \textit{continued}} \\
\toprule
\textbf{Feature} & $\eta^2$ & \shortstack{Qwen3\\1.7B\,$\bullet$} & \shortstack{Qwen3\\4B\,$\blacktriangle$} & \shortstack{Qwen3\\8B\,$\blacksquare$} & \shortstack{Qwen3\\14B\,$\blacktriangledown$} & \shortstack{Qwen3\\32B\,$\spadesuit$} & \shortstack{OLMo-3\\7B\,$\blacklozenge$} & \shortstack{GLM-Z1\\9B\,$\bigstar$} \\
\midrule
\endhead
\midrule
\multicolumn{9}{r}{\textit{continued\ldots}} \\
\endfoot
\bottomrule
\endlastfoot
n\_chars & 0.169 & 12290\textsuperscript{\textcolor{pos1}{$\blacktriangledown$}\textcolor{neg3}{$\blacklozenge$}} & 11863\textsuperscript{\textcolor{neg3}{$\blacklozenge$}} & 11642\textsuperscript{\textcolor{neg3}{$\blacklozenge$}} & 10760\textsuperscript{\textcolor{neg1}{$\bullet$}\textcolor{neg3}{$\blacklozenge$}\textcolor{neg1}{$\bigstar$}} & 10709\textsuperscript{\textcolor{neg3}{$\blacklozenge$}\textcolor{neg1}{$\bigstar$}} & 22914\textsuperscript{\textcolor{pos3}{$\bullet$}\textcolor{pos3}{$\blacktriangle$}\textcolor{pos3}{$\blacksquare$}\textcolor{pos3}{$\blacktriangledown$}\textcolor{pos3}{$\spadesuit$}\textcolor{pos3}{$\bigstar$}} & 13218\textsuperscript{\textcolor{pos1}{$\blacktriangledown$}\textcolor{pos1}{$\spadesuit$}\textcolor{neg3}{$\blacklozenge$}} \\
n\_tokens & 0.161 & 3758\textsuperscript{\textcolor{pos1}{$\blacktriangledown$}\textcolor{pos1}{$\spadesuit$}\textcolor{neg3}{$\blacklozenge$}} & 3541\textsuperscript{\textcolor{neg3}{$\blacklozenge$}} & 3470\textsuperscript{\textcolor{neg3}{$\blacklozenge$}} & 3211\textsuperscript{\textcolor{neg1}{$\bullet$}\textcolor{neg3}{$\blacklozenge$}\textcolor{neg1}{$\bigstar$}} & 3203\textsuperscript{\textcolor{neg1}{$\bullet$}\textcolor{neg3}{$\blacklozenge$}\textcolor{neg1}{$\bigstar$}} & 6819\textsuperscript{\textcolor{pos3}{$\bullet$}\textcolor{pos3}{$\blacktriangle$}\textcolor{pos3}{$\blacksquare$}\textcolor{pos3}{$\blacktriangledown$}\textcolor{pos3}{$\spadesuit$}\textcolor{pos3}{$\bigstar$}} & 3876\textsuperscript{\textcolor{pos1}{$\blacktriangledown$}\textcolor{pos1}{$\spadesuit$}\textcolor{neg3}{$\blacklozenge$}} \\
\end{longtable}
\endgroup
\begingroup
\scriptsize
\setlength{\tabcolsep}{2pt}
\begin{longtable}{lcccccccc}
\caption{Raw mean feature values on musr murder mysteries, features ordered by $\eta^2$ (model factor). A symbol in model $X$'s cell marks a significant difference (Mann--Whitney $U$, BH-FDR) from the model that symbol denotes; \textcolor{pos3}{green} means $X$ is above that model on the feature, \textcolor{neg3}{red} below, and the shade gives the $|d|$ tier (light $0.2$--$0.5$, medium $0.5$--$0.8$, strong $\geq0.8$).}\label{tab:desc-musr}\\
\toprule
\textbf{Feature} & $\eta^2$ & \shortstack{Qwen3\\1.7B\,$\bullet$} & \shortstack{Qwen3\\4B\,$\blacktriangle$} & \shortstack{Qwen3\\8B\,$\blacksquare$} & \shortstack{Qwen3\\14B\,$\blacktriangledown$} & \shortstack{Qwen3\\32B\,$\spadesuit$} & \shortstack{OLMo-3\\7B\,$\blacklozenge$} & \shortstack{GLM-Z1\\9B\,$\bigstar$} \\
\midrule
\endfirsthead
\multicolumn{9}{c}{\tablename\ \thetable\ -- \textit{continued}} \\
\toprule
\textbf{Feature} & $\eta^2$ & \shortstack{Qwen3\\1.7B\,$\bullet$} & \shortstack{Qwen3\\4B\,$\blacktriangle$} & \shortstack{Qwen3\\8B\,$\blacksquare$} & \shortstack{Qwen3\\14B\,$\blacktriangledown$} & \shortstack{Qwen3\\32B\,$\spadesuit$} & \shortstack{OLMo-3\\7B\,$\blacklozenge$} & \shortstack{GLM-Z1\\9B\,$\bigstar$} \\
\midrule
\endhead
\midrule
\multicolumn{9}{r}{\textit{continued\ldots}} \\
\endfoot
\bottomrule
\endlastfoot
tokens\_per\_sent & 0.441 & 13.1\textsuperscript{\textcolor{neg2}{$\blacksquare$}\textcolor{neg3}{$\blacktriangledown$}\textcolor{neg2}{$\spadesuit$}\textcolor{neg3}{$\blacklozenge$}\textcolor{neg3}{$\bigstar$}} & 13.0\textsuperscript{\textcolor{neg2}{$\blacksquare$}\textcolor{neg3}{$\blacktriangledown$}\textcolor{neg2}{$\spadesuit$}\textcolor{neg3}{$\blacklozenge$}\textcolor{neg3}{$\bigstar$}} & 14.1\textsuperscript{\textcolor{pos2}{$\bullet$}\textcolor{pos2}{$\blacktriangle$}\textcolor{neg3}{$\blacklozenge$}\textcolor{neg3}{$\bigstar$}} & 14.4\textsuperscript{\textcolor{pos3}{$\bullet$}\textcolor{pos3}{$\blacktriangle$}\textcolor{neg3}{$\blacklozenge$}\textcolor{neg3}{$\bigstar$}} & 14.1\textsuperscript{\textcolor{pos2}{$\bullet$}\textcolor{pos2}{$\blacktriangle$}\textcolor{neg3}{$\blacklozenge$}\textcolor{neg3}{$\bigstar$}} & 17.1\textsuperscript{\textcolor{pos3}{$\bullet$}\textcolor{pos3}{$\blacktriangle$}\textcolor{pos3}{$\blacksquare$}\textcolor{pos3}{$\blacktriangledown$}\textcolor{pos3}{$\spadesuit$}\textcolor{pos2}{$\bigstar$}} & 16.0\textsuperscript{\textcolor{pos3}{$\bullet$}\textcolor{pos3}{$\blacktriangle$}\textcolor{pos3}{$\blacksquare$}\textcolor{pos3}{$\blacktriangledown$}\textcolor{pos3}{$\spadesuit$}\textcolor{neg2}{$\blacklozenge$}} \\
\end{longtable}
\endgroup
\begingroup
\scriptsize
\setlength{\tabcolsep}{2pt}
\begin{longtable}{lcccccccc}
\caption{Raw mean feature values on strategyqa train, features ordered by $\eta^2$ (model factor). A symbol in model $X$'s cell marks a significant difference (Mann--Whitney $U$, BH-FDR) from the model that symbol denotes; \textcolor{pos3}{green} means $X$ is above that model on the feature, \textcolor{neg3}{red} below, and the shade gives the $|d|$ tier (light $0.2$--$0.5$, medium $0.5$--$0.8$, strong $\geq0.8$).}\label{tab:desc-strategyqa}\\
\toprule
\textbf{Feature} & $\eta^2$ & \shortstack{Qwen3\\1.7B\,$\bullet$} & \shortstack{Qwen3\\4B\,$\blacktriangle$} & \shortstack{Qwen3\\8B\,$\blacksquare$} & \shortstack{Qwen3\\14B\,$\blacktriangledown$} & \shortstack{Qwen3\\32B\,$\spadesuit$} & \shortstack{OLMo-3\\7B\,$\blacklozenge$} & \shortstack{GLM-Z1\\9B\,$\bigstar$} \\
\midrule
\endfirsthead
\multicolumn{9}{c}{\tablename\ \thetable\ -- \textit{continued}} \\
\toprule
\textbf{Feature} & $\eta^2$ & \shortstack{Qwen3\\1.7B\,$\bullet$} & \shortstack{Qwen3\\4B\,$\blacktriangle$} & \shortstack{Qwen3\\8B\,$\blacksquare$} & \shortstack{Qwen3\\14B\,$\blacktriangledown$} & \shortstack{Qwen3\\32B\,$\spadesuit$} & \shortstack{OLMo-3\\7B\,$\blacklozenge$} & \shortstack{GLM-Z1\\9B\,$\bigstar$} \\
\midrule
\endhead
\midrule
\multicolumn{9}{r}{\textit{continued\ldots}} \\
\endfoot
\bottomrule
\endlastfoot
n\_chars & 0.201 & 1239\textsuperscript{\textcolor{neg1}{$\blacktriangle$}\textcolor{neg2}{$\blacksquare$}\textcolor{neg1}{$\blacktriangledown$}\textcolor{neg1}{$\spadesuit$}\textcolor{neg3}{$\blacklozenge$}} & 1539\textsuperscript{\textcolor{pos1}{$\bullet$}\textcolor{neg1}{$\blacksquare$}\textcolor{neg3}{$\blacklozenge$}\textcolor{pos1}{$\bigstar$}} & 1728\textsuperscript{\textcolor{pos2}{$\bullet$}\textcolor{pos1}{$\blacktriangle$}\textcolor{pos1}{$\blacktriangledown$}\textcolor{pos1}{$\spadesuit$}\textcolor{neg2}{$\blacklozenge$}\textcolor{pos2}{$\bigstar$}} & 1469\textsuperscript{\textcolor{pos1}{$\bullet$}\textcolor{neg1}{$\blacksquare$}\textcolor{neg3}{$\blacklozenge$}\textcolor{pos1}{$\bigstar$}} & 1504\textsuperscript{\textcolor{pos1}{$\bullet$}\textcolor{neg1}{$\blacksquare$}\textcolor{neg3}{$\blacklozenge$}\textcolor{pos1}{$\bigstar$}} & 2990\textsuperscript{\textcolor{pos3}{$\bullet$}\textcolor{pos3}{$\blacktriangle$}\textcolor{pos2}{$\blacksquare$}\textcolor{pos3}{$\blacktriangledown$}\textcolor{pos3}{$\spadesuit$}\textcolor{pos3}{$\bigstar$}} & 1230\textsuperscript{\textcolor{neg1}{$\blacktriangle$}\textcolor{neg2}{$\blacksquare$}\textcolor{neg1}{$\blacktriangledown$}\textcolor{neg1}{$\spadesuit$}\textcolor{neg3}{$\blacklozenge$}} \\
\end{longtable}
\endgroup
\begingroup
\scriptsize
\setlength{\tabcolsep}{2pt}
\begin{longtable}{lcccccccc}
\caption{Raw mean feature values on bbh selected, features ordered by $\eta^2$ (model factor). A symbol in model $X$'s cell marks a significant difference (Mann--Whitney $U$, BH-FDR) from the model that symbol denotes; \textcolor{pos3}{green} means $X$ is above that model on the feature, \textcolor{neg3}{red} below, and the shade gives the $|d|$ tier (light $0.2$--$0.5$, medium $0.5$--$0.8$, strong $\geq0.8$).}\label{tab:desc-bbh}\\
\toprule
\textbf{Feature} & $\eta^2$ & \shortstack{Qwen3\\1.7B\,$\bullet$} & \shortstack{Qwen3\\4B\,$\blacktriangle$} & \shortstack{Qwen3\\8B\,$\blacksquare$} & \shortstack{Qwen3\\14B\,$\blacktriangledown$} & \shortstack{Qwen3\\32B\,$\spadesuit$} & \shortstack{OLMo-3\\7B\,$\blacklozenge$} & \shortstack{GLM-Z1\\9B\,$\bigstar$} \\
\midrule
\endfirsthead
\multicolumn{9}{c}{\tablename\ \thetable\ -- \textit{continued}} \\
\toprule
\textbf{Feature} & $\eta^2$ & \shortstack{Qwen3\\1.7B\,$\bullet$} & \shortstack{Qwen3\\4B\,$\blacktriangle$} & \shortstack{Qwen3\\8B\,$\blacksquare$} & \shortstack{Qwen3\\14B\,$\blacktriangledown$} & \shortstack{Qwen3\\32B\,$\spadesuit$} & \shortstack{OLMo-3\\7B\,$\blacklozenge$} & \shortstack{GLM-Z1\\9B\,$\bigstar$} \\
\midrule
\endhead
\midrule
\multicolumn{9}{r}{\textit{continued\ldots}} \\
\endfoot
\bottomrule
\endlastfoot
ttr\_form\_200 & 0.065 & 0.33\textsuperscript{\textcolor{neg1}{$\blacksquare$}\textcolor{neg1}{$\spadesuit$}\textcolor{neg3}{$\blacklozenge$}} & 0.36\textsuperscript{\textcolor{neg2}{$\blacklozenge$}} & 0.39\textsuperscript{\textcolor{pos1}{$\bullet$}\textcolor{neg2}{$\blacklozenge$}\textcolor{pos1}{$\bigstar$}} & 0.35\textsuperscript{\textcolor{neg2}{$\blacklozenge$}} & 0.39\textsuperscript{\textcolor{pos1}{$\bullet$}\textcolor{neg2}{$\blacklozenge$}\textcolor{pos1}{$\bigstar$}} & 0.48\textsuperscript{\textcolor{pos3}{$\bullet$}\textcolor{pos2}{$\blacktriangle$}\textcolor{pos2}{$\blacksquare$}\textcolor{pos2}{$\blacktriangledown$}\textcolor{pos2}{$\spadesuit$}\textcolor{pos3}{$\bigstar$}} & 0.31\textsuperscript{\textcolor{neg1}{$\blacksquare$}\textcolor{neg1}{$\spadesuit$}\textcolor{neg3}{$\blacklozenge$}} \\
ttr\_lemma\_200 & 0.065 & 0.29\textsuperscript{\textcolor{neg1}{$\blacksquare$}\textcolor{neg1}{$\spadesuit$}\textcolor{neg3}{$\blacklozenge$}} & 0.32\textsuperscript{\textcolor{neg2}{$\blacklozenge$}} & 0.34\textsuperscript{\textcolor{pos1}{$\bullet$}\textcolor{neg2}{$\blacklozenge$}\textcolor{pos1}{$\bigstar$}} & 0.30\textsuperscript{\textcolor{neg2}{$\blacklozenge$}} & 0.34\textsuperscript{\textcolor{pos1}{$\bullet$}\textcolor{neg2}{$\blacklozenge$}\textcolor{pos1}{$\bigstar$}} & 0.42\textsuperscript{\textcolor{pos3}{$\bullet$}\textcolor{pos2}{$\blacktriangle$}\textcolor{pos2}{$\blacksquare$}\textcolor{pos2}{$\blacktriangledown$}\textcolor{pos2}{$\spadesuit$}\textcolor{pos3}{$\bigstar$}} & 0.27\textsuperscript{\textcolor{neg1}{$\blacksquare$}\textcolor{neg1}{$\spadesuit$}\textcolor{neg3}{$\blacklozenge$}} \\
\end{longtable}
\endgroup
\twocolumn

\onecolumn
\begingroup
\scriptsize
\setlength{\tabcolsep}{2pt}
\begin{longtable}{lccccccc}
\caption{Mean feature values for successful\,/\,unsuccessful traces on gpqa main, for features significant for at least one model, ordered by the largest across-model effect size. Each cell shows mean$_{\text{correct}}$\,/\,mean$_{\text{incorrect}}$; a symbol marks a significant correct-vs-incorrect difference (Mann--Whitney $U$, BH-FDR), \textcolor{pos3}{green} when the feature is higher in correct traces and \textcolor{neg3}{red} when higher in incorrect ones, shaded by the $|d|$ tier (light $0.2$--$0.5$, medium $0.5$--$0.8$, strong $\geq0.8$).}\label{tab:corr-gpqa}\\
\toprule
\textbf{Feature} & \shortstack{Qwen3\\1.7B} & \shortstack{Qwen3\\4B} & \shortstack{Qwen3\\8B} & \shortstack{Qwen3\\14B} & \shortstack{Qwen3\\32B} & \shortstack{OLMo-3\\7B} & \shortstack{GLM-Z1\\9B} \\
\midrule
\endfirsthead
\multicolumn{8}{c}{\tablename\ \thetable\ -- \textit{continued}} \\
\toprule
\textbf{Feature} & \shortstack{Qwen3\\1.7B} & \shortstack{Qwen3\\4B} & \shortstack{Qwen3\\8B} & \shortstack{Qwen3\\14B} & \shortstack{Qwen3\\32B} & \shortstack{OLMo-3\\7B} & \shortstack{GLM-Z1\\9B} \\
\midrule
\endhead
\midrule
\multicolumn{8}{r}{\textit{continued\ldots}} \\
\endfoot
\bottomrule
\endlastfoot
n\_chars & 10782/12997\textsuperscript{\textcolor{neg1}{$\bigstar$}} & 9496/13663\textsuperscript{\textcolor{neg2}{$\bigstar$}} & 9812/13953\textsuperscript{\textcolor{neg2}{$\bigstar$}} & 8751/13319\textsuperscript{\textcolor{neg2}{$\bigstar$}} & 8251/14952\textsuperscript{\textcolor{neg3}{$\bigstar$}} & 15786/26466\textsuperscript{\textcolor{neg3}{$\bigstar$}} & 10029/17141\textsuperscript{\textcolor{neg2}{$\bigstar$}} \\
n\_tokens & 3309/3968 & 2897/4030\textsuperscript{\textcolor{neg1}{$\bigstar$}} & 2976/4093\textsuperscript{\textcolor{neg1}{$\bigstar$}} & 2633/3947\textsuperscript{\textcolor{neg2}{$\bigstar$}} & 2493/4428\textsuperscript{\textcolor{neg2}{$\bigstar$}} & 4685/7883\textsuperscript{\textcolor{neg3}{$\bigstar$}} & 3056/4886\textsuperscript{\textcolor{neg2}{$\bigstar$}} \\
n\_sentences & 198/238\textsuperscript{\textcolor{neg1}{$\bigstar$}} & 181/257\textsuperscript{\textcolor{neg2}{$\bigstar$}} & 187/260\textsuperscript{\textcolor{neg2}{$\bigstar$}} & 164/248\textsuperscript{\textcolor{neg2}{$\bigstar$}} & 160/290\textsuperscript{\textcolor{neg2}{$\bigstar$}} & 276/465\textsuperscript{\textcolor{neg3}{$\bigstar$}} & 187/314\textsuperscript{\textcolor{neg2}{$\bigstar$}} \\
upos\_SYM & 2.44/1.81 & 2.79/1.60\textsuperscript{\textcolor{pos1}{$\bigstar$}} & 2.74/1.64\textsuperscript{\textcolor{pos1}{$\bigstar$}} & 2.76/1.72\textsuperscript{\textcolor{pos1}{$\bigstar$}} & 2.74/1.60\textsuperscript{\textcolor{pos1}{$\bigstar$}} & 2.46/1.98 & 3.15/1.39\textsuperscript{\textcolor{pos2}{$\bigstar$}} \\
dep\_parataxis & 1.26/1.13 & 1.41/1.10\textsuperscript{\textcolor{pos1}{$\bigstar$}} & 1.47/1.17\textsuperscript{\textcolor{pos1}{$\bigstar$}} & 1.53/1.13\textsuperscript{\textcolor{pos1}{$\bigstar$}} & 1.45/1.17 & 1.61/1.70 & 1.76/1.24\textsuperscript{\textcolor{pos2}{$\bigstar$}} \\
\end{longtable}
\endgroup
\begingroup
\scriptsize
\setlength{\tabcolsep}{2pt}
\begin{longtable}{lccccccc}
\caption{Mean feature values for successful\,/\,unsuccessful traces on musr murder mysteries, for features significant for at least one model, ordered by the largest across-model effect size. Each cell shows mean$_{\text{correct}}$\,/\,mean$_{\text{incorrect}}$; a symbol marks a significant correct-vs-incorrect difference (Mann--Whitney $U$, BH-FDR), \textcolor{pos3}{green} when the feature is higher in correct traces and \textcolor{neg3}{red} when higher in incorrect ones, shaded by the $|d|$ tier (light $0.2$--$0.5$, medium $0.5$--$0.8$, strong $\geq0.8$).}\label{tab:corr-musr}\\
\toprule
\textbf{Feature} & \shortstack{Qwen3\\1.7B} & \shortstack{Qwen3\\4B} & \shortstack{Qwen3\\8B} & \shortstack{Qwen3\\14B} & \shortstack{Qwen3\\32B} & \shortstack{OLMo-3\\7B} & \shortstack{GLM-Z1\\9B} \\
\midrule
\endfirsthead
\multicolumn{8}{c}{\tablename\ \thetable\ -- \textit{continued}} \\
\toprule
\textbf{Feature} & \shortstack{Qwen3\\1.7B} & \shortstack{Qwen3\\4B} & \shortstack{Qwen3\\8B} & \shortstack{Qwen3\\14B} & \shortstack{Qwen3\\32B} & \shortstack{OLMo-3\\7B} & \shortstack{GLM-Z1\\9B} \\
\midrule
\endhead
\midrule
\multicolumn{8}{r}{\textit{continued\ldots}} \\
\endfoot
\bottomrule
\endlastfoot
n\_chars & 5971/7218 & 4877/6232\textsuperscript{\textcolor{neg1}{$\bigstar$}} & 3909/5920\textsuperscript{\textcolor{neg2}{$\bigstar$}} & 3859/5159\textsuperscript{\textcolor{neg2}{$\bigstar$}} & 3611/5048\textsuperscript{\textcolor{neg2}{$\bigstar$}} & 5334/5904 & 2797/3019 \\
n\_tokens & 1690/2034 & 1354/1723\textsuperscript{\textcolor{neg1}{$\bigstar$}} & 1062/1605\textsuperscript{\textcolor{neg2}{$\bigstar$}} & 1032/1394\textsuperscript{\textcolor{neg2}{$\bigstar$}} & 957/1338\textsuperscript{\textcolor{neg2}{$\bigstar$}} & 1378/1535 & 733/788 \\
n\_sentences & 133/157 & 108/142 & 76.5/120\textsuperscript{\textcolor{neg2}{$\bigstar$}} & 73.3/100\textsuperscript{\textcolor{neg2}{$\bigstar$}} & 69.6/97.2\textsuperscript{\textcolor{neg2}{$\bigstar$}} & 82.7/92.2 & 47.5/52.8 \\
aux\_Sing+1 & 0.28/0.59 & 0.29/0.49 & 0.21/0.86\textsuperscript{\textcolor{neg2}{$\bigstar$}} & 0.33/0.32 & 0.17/0.23 & 0.19/0.17 & 0.10/0.16 \\
subj\_pre & 98.3/98.7 & 97.8/98.3 & 96.9/98.2\textsuperscript{\textcolor{neg2}{$\bigstar$}} & 97.1/98.0 & 96.1/97.0 & 97.8/98.0 & 95.8/96.7 \\
subj\_post & 1.74/1.34 & 2.20/1.74 & 3.10/1.80\textsuperscript{\textcolor{pos2}{$\bigstar$}} & 2.94/2.04 & 3.88/2.97 & 2.19/2.01 & 4.16/3.32 \\
dep\_expl & 0.20/0.15 & 0.21/0.16 & 0.32/0.19\textsuperscript{\textcolor{pos2}{$\bigstar$}} & 0.33/0.23 & 0.43/0.32\textsuperscript{\textcolor{pos1}{$\bigstar$}} & 0.22/0.20 & 0.40/0.34 \\
upos\_SCONJ & 2.78/2.82 & 2.27/2.42 & 2.07/2.50\textsuperscript{\textcolor{neg2}{$\bigstar$}} & 2.26/2.53 & 2.10/2.40\textsuperscript{\textcolor{neg1}{$\bigstar$}} & 2.17/2.21 & 1.83/2.02 \\
\end{longtable}
\endgroup
\begingroup
\scriptsize
\setlength{\tabcolsep}{2pt}
\begin{longtable}{lccccccc}
\caption{Mean feature values for successful\,/\,unsuccessful traces on strategyqa train, for features significant for at least one model, ordered by the largest across-model effect size. Each cell shows mean$_{\text{correct}}$\,/\,mean$_{\text{incorrect}}$; a symbol marks a significant correct-vs-incorrect difference (Mann--Whitney $U$, BH-FDR), \textcolor{pos3}{green} when the feature is higher in correct traces and \textcolor{neg3}{red} when higher in incorrect ones, shaded by the $|d|$ tier (light $0.2$--$0.5$, medium $0.5$--$0.8$, strong $\geq0.8$).}\label{tab:corr-strategyqa}\\
\toprule
\textbf{Feature} & \shortstack{Qwen3\\1.7B} & \shortstack{Qwen3\\4B} & \shortstack{Qwen3\\8B} & \shortstack{Qwen3\\14B} & \shortstack{Qwen3\\32B} & \shortstack{OLMo-3\\7B} & \shortstack{GLM-Z1\\9B} \\
\midrule
\endfirsthead
\multicolumn{8}{c}{\tablename\ \thetable\ -- \textit{continued}} \\
\toprule
\textbf{Feature} & \shortstack{Qwen3\\1.7B} & \shortstack{Qwen3\\4B} & \shortstack{Qwen3\\8B} & \shortstack{Qwen3\\14B} & \shortstack{Qwen3\\32B} & \shortstack{OLMo-3\\7B} & \shortstack{GLM-Z1\\9B} \\
\midrule
\endhead
\midrule
\multicolumn{8}{r}{\textit{continued\ldots}} \\
\endfoot
\bottomrule
\endlastfoot
n\_chars & 1161/1364\textsuperscript{\textcolor{neg1}{$\bigstar$}} & 1401/1877\textsuperscript{\textcolor{neg2}{$\bigstar$}} & 1578/2174\textsuperscript{\textcolor{neg2}{$\bigstar$}} & 1374/1790\textsuperscript{\textcolor{neg2}{$\bigstar$}} & 1401/1932\textsuperscript{\textcolor{neg2}{$\bigstar$}} & 2791/3470\textsuperscript{\textcolor{neg1}{$\bigstar$}} & 1165/1405\textsuperscript{\textcolor{neg1}{$\bigstar$}} \\
n\_tokens & 313/371\textsuperscript{\textcolor{neg1}{$\bigstar$}} & 377/509\textsuperscript{\textcolor{neg2}{$\bigstar$}} & 417/579\textsuperscript{\textcolor{neg2}{$\bigstar$}} & 360/472\textsuperscript{\textcolor{neg2}{$\bigstar$}} & 369/512\textsuperscript{\textcolor{neg2}{$\bigstar$}} & 722/904\textsuperscript{\textcolor{neg1}{$\bigstar$}} & 304/370\textsuperscript{\textcolor{neg1}{$\bigstar$}} \\
n\_sentences & 21.3/24.7\textsuperscript{\textcolor{neg1}{$\bigstar$}} & 25.8/34.0\textsuperscript{\textcolor{neg2}{$\bigstar$}} & 27.7/37.8\textsuperscript{\textcolor{neg2}{$\bigstar$}} & 23.9/30.3\textsuperscript{\textcolor{neg1}{$\bigstar$}} & 24.7/33.6\textsuperscript{\textcolor{neg2}{$\bigstar$}} & 44.1/54.6\textsuperscript{\textcolor{neg1}{$\bigstar$}} & 20.4/24.7\textsuperscript{\textcolor{neg1}{$\bigstar$}} \\
ttr\_form\_200 & 0.32/0.39\textsuperscript{\textcolor{neg1}{$\bigstar$}} & 0.41/0.50\textsuperscript{\textcolor{neg1}{$\bigstar$}} & 0.47/0.53 & 0.42/0.51\textsuperscript{\textcolor{neg1}{$\bigstar$}} & 0.46/0.55\textsuperscript{\textcolor{neg1}{$\bigstar$}} & 0.60/0.59 & 0.35/0.44\textsuperscript{\textcolor{neg1}{$\bigstar$}} \\
ttr\_lemma\_200 & 0.28/0.35\textsuperscript{\textcolor{neg1}{$\bigstar$}} & 0.36/0.44\textsuperscript{\textcolor{neg1}{$\bigstar$}} & 0.42/0.48 & 0.38/0.45\textsuperscript{\textcolor{neg1}{$\bigstar$}} & 0.41/0.49\textsuperscript{\textcolor{neg1}{$\bigstar$}} & 0.53/0.53 & 0.32/0.40\textsuperscript{\textcolor{neg1}{$\bigstar$}} \\
\end{longtable}
\endgroup
\begingroup
\scriptsize
\setlength{\tabcolsep}{2pt}
\begin{longtable}{lccccccc}
\caption{Mean feature values for successful\,/\,unsuccessful traces on bbh selected, for features significant for at least one model, ordered by the largest across-model effect size. Each cell shows mean$_{\text{correct}}$\,/\,mean$_{\text{incorrect}}$; a symbol marks a significant correct-vs-incorrect difference (Mann--Whitney $U$, BH-FDR), \textcolor{pos3}{green} when the feature is higher in correct traces and \textcolor{neg3}{red} when higher in incorrect ones, shaded by the $|d|$ tier (light $0.2$--$0.5$, medium $0.5$--$0.8$, strong $\geq0.8$).}\label{tab:corr-bbh}\\
\toprule
\textbf{Feature} & \shortstack{Qwen3\\1.7B} & \shortstack{Qwen3\\4B} & \shortstack{Qwen3\\8B} & \shortstack{Qwen3\\14B} & \shortstack{Qwen3\\32B} & \shortstack{OLMo-3\\7B} & \shortstack{GLM-Z1\\9B} \\
\midrule
\endfirsthead
\multicolumn{8}{c}{\tablename\ \thetable\ -- \textit{continued}} \\
\toprule
\textbf{Feature} & \shortstack{Qwen3\\1.7B} & \shortstack{Qwen3\\4B} & \shortstack{Qwen3\\8B} & \shortstack{Qwen3\\14B} & \shortstack{Qwen3\\32B} & \shortstack{OLMo-3\\7B} & \shortstack{GLM-Z1\\9B} \\
\midrule
\endhead
\midrule
\multicolumn{8}{r}{\textit{continued\ldots}} \\
\endfoot
\bottomrule
\endlastfoot
upos\_PART & 1.77/2.93\textsuperscript{\textcolor{neg2}{$\bigstar$}} & 1.91/3.16\textsuperscript{\textcolor{neg2}{$\bigstar$}} & 1.95/3.62\textsuperscript{\textcolor{neg3}{$\bigstar$}} & 1.89/3.94\textsuperscript{\textcolor{neg3}{$\bigstar$}} & 1.93/3.48\textsuperscript{\textcolor{neg3}{$\bigstar$}} & 2.01/3.41\textsuperscript{\textcolor{neg3}{$\bigstar$}} & 1.89/3.31\textsuperscript{\textcolor{neg3}{$\bigstar$}} \\
avg\_verb\_edges & 2.35/2.64\textsuperscript{\textcolor{neg2}{$\bigstar$}} & 2.44/2.75\textsuperscript{\textcolor{neg3}{$\bigstar$}} & 2.43/2.77\textsuperscript{\textcolor{neg3}{$\bigstar$}} & 2.44/2.82\textsuperscript{\textcolor{neg3}{$\bigstar$}} & 2.47/2.77\textsuperscript{\textcolor{neg3}{$\bigstar$}} & 2.48/2.71\textsuperscript{\textcolor{neg3}{$\bigstar$}} & 2.41/2.69\textsuperscript{\textcolor{neg2}{$\bigstar$}} \\
dep\_mark & 2.80/4.19\textsuperscript{\textcolor{neg2}{$\bigstar$}} & 3.21/5.01\textsuperscript{\textcolor{neg3}{$\bigstar$}} & 3.10/4.92\textsuperscript{\textcolor{neg3}{$\bigstar$}} & 3.01/4.92\textsuperscript{\textcolor{neg3}{$\bigstar$}} & 3.08/4.74\textsuperscript{\textcolor{neg3}{$\bigstar$}} & 2.86/4.36\textsuperscript{\textcolor{neg3}{$\bigstar$}} & 2.74/4.15\textsuperscript{\textcolor{neg3}{$\bigstar$}} \\
upos\_SCONJ & 2.11/3.18\textsuperscript{\textcolor{neg2}{$\bigstar$}} & 2.46/4.05\textsuperscript{\textcolor{neg3}{$\bigstar$}} & 2.29/3.82\textsuperscript{\textcolor{neg3}{$\bigstar$}} & 2.28/3.81\textsuperscript{\textcolor{neg3}{$\bigstar$}} & 2.27/3.65\textsuperscript{\textcolor{neg3}{$\bigstar$}} & 2.11/3.24\textsuperscript{\textcolor{neg3}{$\bigstar$}} & 1.99/3.16\textsuperscript{\textcolor{neg3}{$\bigstar$}} \\
\end{longtable}
\endgroup
\twocolumn

\end{document}